\pdfoutput=1
\PassOptionsToPackage{table}{xcolor}
\documentclass{article}

\usepackage{microtype}
\usepackage{graphicx}
\usepackage{booktabs}
\usepackage{hyperref}

\makeatletter
\let\arxiv@addcontentsline\addcontentsline
\usepackage[preprint]{icml2027}
\let\addcontentsline\arxiv@addcontentsline
\makeatother

\usepackage{url}
\usepackage{amssymb}
\usepackage{amsmath}
\usepackage{latexsym}
\usepackage{amsthm}
\usepackage{titletoc}
\titlecontents{section}[1.5em]
    {\addvspace{6pt}\bfseries}
    {\contentslabel{1.5em}}
    {\hspace*{-1.5em}}
    {\titlerule*[0.5pc]{.}\contentspage}
\titlecontents{subsection}[3.8em]
    {}
    {\contentslabel{2.3em}}
    {\hspace*{-2.3em}}
    {\titlerule*[0.5pc]{.}\contentspage}
\hypersetup{linktoc=page}
\usepackage[capitalize,noabbrev]{cleveref}

\usepackage[T1]{fontenc}
\usepackage[utf8]{inputenc}
\IfFileExists{inconsolata.sty}{\usepackage{inconsolata}}{}
\usepackage{float}
\usepackage{placeins}

\theoremstyle{plain}
\newtheorem{theorem}{Theorem}[section]
\newtheorem{proposition}[theorem]{Proposition}

\hypersetup{
  pdftitle={Exploiting Symmetry in Low-Rank Decomposition for LoRA Fusion},
  pdfauthor={Zaiyi Zheng, Binchi Zhang, Liang Wu, Jundong Li},
}

\newcommand{\codeurl}{\url{https://github.com/zhengzaiyi/GRA}}

\icmltitlerunning{Exploiting Symmetry in Low-Rank Decomposition for LoRA Fusion}

\begin{document}

\twocolumn[
  \icmltitle{Exploiting Symmetry in Low-Rank Decomposition for LoRA Fusion}

  \icmlsetsymbol{equal}{*}

  \begin{icmlauthorlist}
    \icmlauthor{Zaiyi Zheng}{equal,uva}
    \icmlauthor{Binchi Zhang}{equal,uva}
    \icmlauthor{Liang Wu}{nokia}
    \icmlauthor{Jundong Li}{uva}
  \end{icmlauthorlist}

  \icmlaffiliation{uva}{University of Virginia}
  \icmlaffiliation{nokia}{Nokia}

  \icmlcorrespondingauthor{Jundong Li}{jundong@virginia.edu}

  \icmlkeywords{LoRA, Model Fusion, Parameter-Efficient Training, Parameter Symmetry}

  \vskip 0.3in
]

\printAffiliationsAndNotice{\icmlEqualContribution}

\begin{abstract}
Low-Rank Adaptation (LoRA) is widely used to fine-tune Large Language Models across diverse downstream tasks, motivating model fusion as a way to integrate multiple task-specific LoRA adapters into a single model without access to the original training data. Existing LoRA fusion methods, ranging from naive averaging to interference-resolution approaches, overlook a key geometric property of the LoRA parameter space: LoRA adapters admit multiple reparameterizations that are functionally equivalent, a property we refer to as low-rank decomposition (LRD) symmetry. Ignoring this symmetry, however, causes direct fusion of independently trained adapters to suffer from parameter-space misalignment, leading to degraded representations and performance. To address this issue, we propose a \textbf{symmetry-aware parameter alignment} framework that maps LoRA adapters into a shared latent basis prior to fusion, first through a closed-form rotational alignment and then through a gradient-based refinement that relaxes orthogonality to the wider space of invertible reparameterizations. Our method is a plug-and-play enhancement compatible with existing LoRA fusion techniques. Extensive experiments on real-world benchmarks show broad improvements across diverse fusion methods. Our implementation is available on~\codeurl.
\end{abstract}

\section{Introduction}

Parameter-efficient fine-tuning (PEFT)~\citep{han2024parameterefficientfinetuninglargemodels} has emerged as a cornerstone paradigm for adapting Large Language Models (LLMs) to diverse downstream tasks. 
As a representative PEFT method, Low-Rank Adaptation (LoRA)~\citep{hu2022lora} decomposes high-dimensional weight updates into the product of two low-rank matrices, $\Delta W = BA$.
This structure drastically reduces the number of trainable parameters while enabling modular task adaptation, where the base model is fine-tuned on different tasks using different LoRA adapters.
However, as the ecosystem of task-specific LoRA adapters grows, maintaining a large collection of adapters introduces increasing memory overhead and deployment complexity.

Model fusion, which combines multiple models into a single unified model without access to the original training data, has therefore attracted significant attention as a mechanism for integrating LoRA adapters.
Existing LoRA fusion approaches range from simple arithmetic averaging~\citep{wortsman2022model} to more sophisticated preprocessing techniques such as TIES~\citep{yadav2023ties} and DARE~\citep{yu2024language}, which mitigate parameter interference through trimming and sign resolution (TIES) and random drop-and-rescale (DARE), respectively.
Many of these approaches operate directly on the low-rank factors $(A,B)$ of LoRA adapters and implicitly assume that independently trained adapters share a comparable latent coordinate system.
In other words, dimensions at the same position in different adapters are treated as semantically aligned and therefore safe to combine in an element-wise manner.

However, this assumption is problematic due to the inherent non-identifiability of low-rank decompositions.
For any LoRA adapter $(A,B)$, there exist infinitely many equivalent factorizations related by symmetry transformations such as $(A,B) \sim (R^{-1}A, BR)$ that produce the same weight update $\Delta W = BA$.
Although these factorizations are functionally identical, their latent rank spaces may be expressed in different coordinate systems.
Consequently, independently trained adapters can exhibit substantial subspace misalignment even when their induced weight updates are comparable.
Directly merging the factors of such adapters mixes parameters defined in incompatible bases, leading to destructive interference during fusion.

\begin{figure}[t]
  \centering
    \includegraphics[width=0.95\columnwidth]{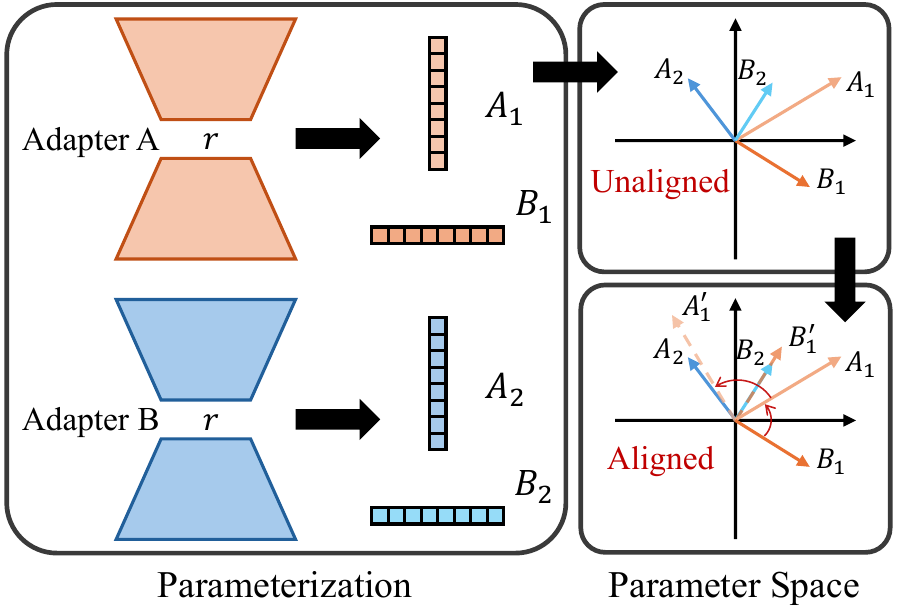}
  \caption{Illustration of the subspace misalignment problem in LoRA fusion. While two adapters may induce identical weight updates ($\Delta W_1 = \Delta W_2$), their latent rank spaces can differ by symmetry transformations. Direct averaging in mismatched coordinate systems causes destructive interference, whereas our pre-fusion alignment restores geometric correspondence.} 
\label{fig:motivation}
\end{figure}

To address this issue, we propose a \textbf{symmetry-aware parameter alignment framework} that acts as a plug-and-play module for LoRA fusion algorithms.
Our key insight is that LoRA's low-rank parameterization introduces intrinsic symmetry, making the factor representation non-unique.
Although equivalent factorizations yield identical model behavior individually, their parameters may not be directly comparable across adapters.
Unlike prior works that focus on \textit{how} to fuse adapters (e.g., pruning or resolving sign conflicts), our work focuses on \textit{where} fusion should occur in parameter space.
As illustrated in~\Cref{fig:motivation}, we transform LoRA adapters into a shared geometric basis \textit{before} fusion, thereby resolving symmetry-induced misalignment.
In practice, we adopt one adapter as a reference and align all other adapters to its coordinate system.
We emphasize that this reference defines a shared \emph{gauge} for factor-space fusion rather than a globally canonical basis for all adapters: our goal is to reduce the measurable factor-space mismatch caused by low-rank non-identifiability, not to eliminate all coordinate ambiguity.

Our framework consists of two complementary stages that progressively reduce the discrepancy between the target and the reference adapters under the symmetry of low-rank decomposition:
(i) \emph{Geometric Alignment (rotation-based)}.
We first exploit the rotational symmetry of low-rank factorization to obtain an orthogonal alignment between adapters.
This step admits a stable closed-form solution and establishes a shared geometric coordinate system for independently trained adapters.
(ii) \emph{Refined Alignment (optimization-based)}.
While rotation corrects differences in latent bases, it cannot fully capture all transformations allowed by low-rank symmetry.
Starting from the rotation solution, we further perform gradient-based refinement that expands the search space beyond orthogonal transformations, allowing subtle non-orthogonal adjustments that better align the functional behavior of adapters.

Furthermore, we introduce three structural variants of our method: \textbf{A-only}, \textbf{B-only}, and \textbf{Joint} alignment, which respectively align the input projection ($A$), the output projection ($B$), or both components.
These variants are not a nested component ablation; rather, they are three distinct alignment objectives over the same LRD-preserving reparameterization, enabling flexible control over where alignment pressure is applied within the LoRA factors.
Our contributions are summarized as follows:
\begin{itemize}
\setlength\itemsep{0em}

\item \textbf{Symmetry-Induced Misalignment Analysis}. 
We identify subspace misalignment arising from low-rank decomposition invariance as an overlooked source of error in LoRA fusion. 
Our analysis highlights that independently trained adapters may reside in incompatible coordinate systems even when their functional updates are comparable.

\item \textbf{A Fusion-Agnostic Alignment Framework}. 
We propose a two-stage alignment framework combining closed-form geometric initialization with gradient-based refinement.
The method is compatible with a wide range of existing LoRA fusion algorithms and can be applied as a lightweight preprocessing step.

\item \textbf{Empirical Evaluation}. 
Experiments across multiple benchmarks demonstrate broad average improvements of our method for diverse fusion baselines while preserving the behavior of individual adapters.

\end{itemize}

\section{Preliminaries}

\noindent\textbf{Low Rank Adaptation for Language Models.}
Low-Rank Adaptation (LoRA)~\citep{hu2022lora} hypothesizes that the change in weights during model adaptation has a low intrinsic rank. For a pre-trained weight matrix $W_0 \in \mathbb{R}^{d \times k}$, LoRA constrains its update $\Delta W$ by decomposing it into the product of two low-rank matrices $B \in \mathbb{R}^{d \times r}$ and $A \in \mathbb{R}^{r \times k}$, where rank $r \ll \min(d, k)$. The forward pass is modified as:
\begin{equation}
    h = W_0 x + \Delta W x = W_0 x + B A x,
\end{equation}
where $x$ denotes the input activation to the weight matrix $W_0$. LoRA enables indirect training of each dense layer in a neural network by injecting and optimizing low-rank decomposition matrices ($\Delta W=BA$) that represent the layer's weight updates, while keeping the original weight matrix $W_0$ frozen~\citep{hu2022lora}.

\noindent\textbf{LoRA Fusion for Multi-Task Learning.}
We consider a set of $N$ task-specific LoRA adapters 
$\{\theta_0, \dots, \theta_{N-1}\}$ 
trained from the same base model $W_0$. Each module 
$\theta_i = \{A_i, B_i\}$ 
encodes the learned knowledge from task $i$. The goal of model fusion is to combine these modules into a single unified module 
$\theta_{f}$ 
that performs well across tasks. A general fusion framework can be expressed as:
\begin{equation}
    \theta_{f} = f(\{\theta_0, \theta_1, \dots, \theta_{N-1}\}),
\end{equation}
where $f$ represents the fusion function. Existing methods like Fisher~\citep{matena2022merging} and TIES~\citep{yadav2023ties} perform such aggregation element-wise on the parameters $A$, $B$. A consolidated summary of the symbols used throughout the paper is provided in \Cref{app:notation}.

\begin{figure*}[t]
    \centering
    \includegraphics[width=0.9\linewidth]{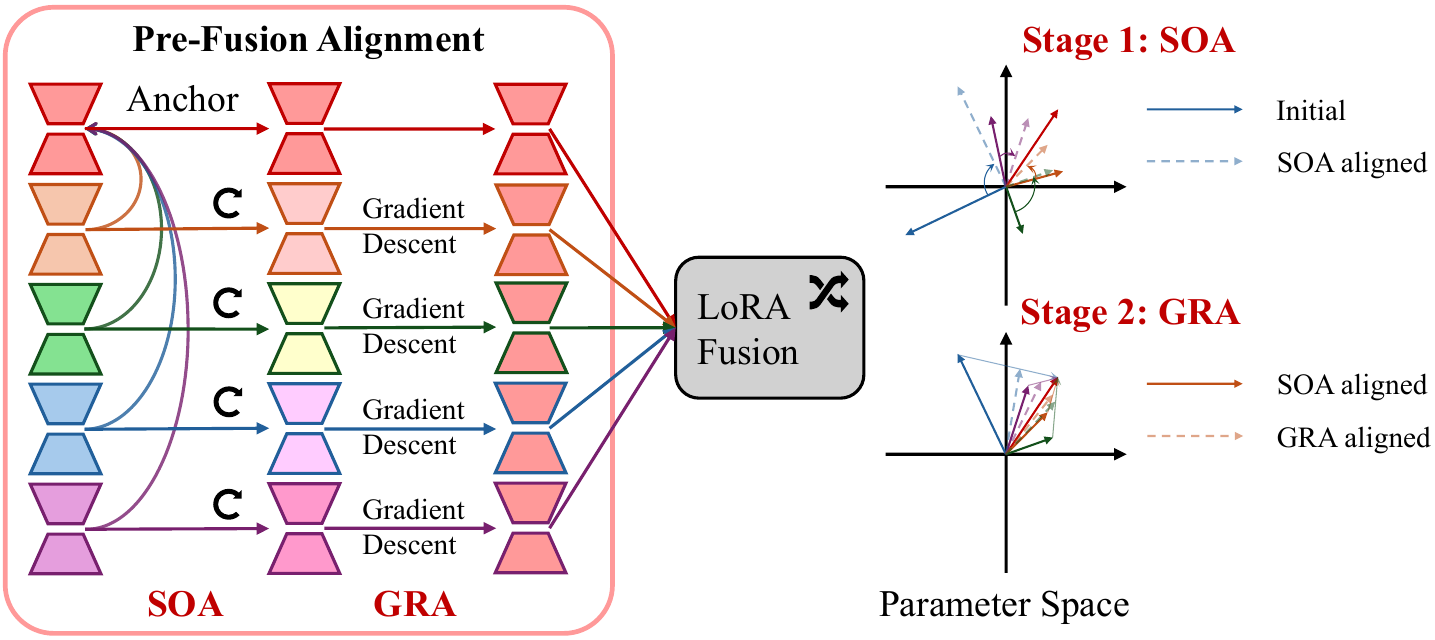}
    \caption{Overview of our symmetry-aware alignment framework. We first choose an anchor adapter from the independently trained LoRA adapters. For the first stage (SOA), we find the optimal rotation that makes each remaining adapter closest to the anchor by solving the Orthogonal Procrustes problem in \Cref{eq:soa_joint_min}. In the second stage (GRA), we aim to minimize the distance to ensure the linear transformations align each remaining adapter to the anchor adapter.}
    \label{fig:method}
\end{figure*}
\section{Methodology}

In this section, we present a framework for aligning LoRA adapters prior to fusion. Our method targets factor-space LoRA fusion, where adapters are merged directly through their low-rank factors. The key idea is to exploit the intrinsic symmetry of low-rank decomposition to map independently trained adapters into a shared latent basis before fusion. We first introduce the theoretical foundation of low-rank decomposition (LRD) symmetry in LoRA, and then describe our two-stage alignment procedure: SVD-based Orthogonal Alignment (SOA) and Gradient-based Refined Alignment (GRA). An overview of the framework is shown in \Cref{fig:method}, with the full procedure given in \Cref{alg:main}.

\subsection{Low-Rank Decomposition Symmetry}

LoRA's low-rank formulation introduces an inherent reparameterization freedom: different pairs of $(B, A)$ can yield the same update $\Delta W = BA$. 
We characterize this symmetry under linear transformations of the latent rank-$r$ space and use it as the foundation of our alignment procedure.

\begin{proposition}[Low-Rank Decomposition Symmetry]
\label[proposition]{prop:lora_sym}
Let $\theta = \{A, B\}$ be the weight update of a LoRA adapter, where $B \in \mathbb{R}^{d \times r}$ and $A \in \mathbb{R}^{r \times k}$. 
For any invertible matrix $R \in \mathbb{R}^{r \times r}$ (i.e., $rank(R)=r$), the reparameterization
\begin{equation}\label{equ:rot}
    \tilde{B} = BR, \qquad \tilde{A} = R^{-1}A
\end{equation}
preserves the LoRA update, namely $\tilde{B}\tilde{A} = BA$ (equivalently, $\Delta \tilde{W}=\Delta W$).
\end{proposition}

We leave the proof in~\Cref{pro:posi}. This symmetry implies that the learned factors $A$ and $B$ are not unique: a LoRA adapter is identifiable only up to an equivalence class of invertible basis transformations in the latent rank-$r$ space. Consequently, independently trained adapters may represent functionally valid solutions in different latent bases. For fusion methods that operate directly on the LoRA factors, such non-identifiability can cause subspace misalignment: coordinates at the same position across adapters need not correspond to the same latent direction. Directly combining these factors therefore mixes incompatible bases and can degrade fusion performance. Our alignment can thus be viewed as a \emph{reference-gauge} step: it selects a more compatible factor representative within each adapter's LRD-equivalent class before factor-space fusion, without altering the induced update $\Delta W$ of any individual adapter.

\subsection{SVD-based Orthogonal Alignment (SOA)}

We first seek a coarse but robust alignment by restricting the transformation $R$ to the orthogonal group, i.e., $R^{-1}=R^{\top}$. This isolates the dominant basis mismatch while preserving norms and numerical stability, and also yields a closed-form optimum that serves as a principled initialization for later refinement. To address the misalignment issue, we designate one adapter (denoted by $\theta_0$) as the anchor adapter, and align all other adapters $\theta_i$ ($0<i<N$) toward it. We consider three alignment objectives: aligning only $A$, aligning only $B$, and aligning both jointly.

\noindent\textbf{Anchor selection.}
Rather than choosing an arbitrary task adapter as the reference, we adopt a reproducible, data-free \emph{medoid} rule: we select the adapter with the smallest mean Frobenius distance to the remaining adapters in the pool. This makes the reference a fixed gauge choice rather than a task preference. Aligned main-table results use this medoid anchor. We quantify anchor sensitivity in \Cref{app:anchor}.

\noindent\textbf{Optimization Objective (A-only / B-only).}
For each non-anchor adapter $\theta_i=\{A_i,B_i\}$, we first study the simpler setting that aligns only one factor to its anchor counterpart. The other factor is updated according to~\Cref{equ:rot} to preserve functional equivalence. Denote the orthogonal group by $\mathcal{O}(r)=\{R\in\mathbb{R}^{r\times r}\mid R^{\top}R=I\}$. The objectives are
\begin{equation}
\label{eq:soa_ABonly_min}
\left\{
\begin{aligned}
\min_{R \in \mathcal{O}(r)} &\quad  \|B_iR - B_0\|_F^2 , \text{ \textit{(B-only)}},\\
\min_{R \in \mathcal{O}(r)} &\quad \|R^{\top}A_i - A_0\|_F^2 , \text{ \textit{(A-only)}}.
\end{aligned}
\right.
\end{equation}

The following theorem gives the optimal solution. We leave the proof in \Cref{pro:abonly}.

\begin{theorem}
\label{thm:soa_opt_abonly}
For either objective in \Cref{eq:soa_ABonly_min}, define the correlation matrix as
\begin{equation}
M=
\begin{cases}
B_i^{\top}B_0, & \text{(B-only)},\\
A_iA_0^{\top}, & \text{(A-only)}.
\end{cases}
\end{equation}
Let $U\Sigma V^{\top}$ be the SVD of $M$. Then the optimal solution is
$R_i^*=UV^{\top}\in \mathcal{O}(r)$. 
\end{theorem}

\noindent\textbf{Optimization Objective (Joint).}
We next consider a unified formulation that jointly aligns both LoRA factors. For each non-anchor adapter $\theta_i=\{A_i,B_i\}$, we seek a single orthogonal transformation that simultaneously matches it to the anchor adapter $\theta_0=\{A_0,B_0\}$:
\begin{equation}
\label{eq:soa_joint_min}
\min_{R \in \mathcal{O}(r)} 
\ \|B_iR - B_0\|_F^2 + \|R^{\top}A_i - A_0\|_F^2 .
\end{equation}

\begin{theorem}
\label{thm:soa_opt_joint}
Define
\begin{equation}
M_{\mathrm{joint}} = B_i^{\top}B_0 + A_iA_0^{\top}.
\end{equation}
Let $M_{\mathrm{joint}} = U\Sigma V^{\top}$ be its singular value decomposition. Then the optimal orthogonal transformation for \Cref{eq:soa_joint_min} is
\begin{equation}
R_i^* = UV^{\top}\in \mathcal{O}(r).
\end{equation}
\end{theorem}

We leave the proof in \Cref{pro_joint}. This analytical solution provides a fast and globally optimal solution within the orthogonal group, without iterative optimization. Importantly, these variants are not nested: the A-only and B-only objectives prioritize one factor, whereas the joint objective aligns both factors simultaneously. In all three cases, after solving the selected objective, both factors are transformed as $(B_iR,R^{-1}A_i)$ so that the induced update $B_iA_i$ is preserved before fusion; the variants differ only in where the alignment pressure is placed, not in whether functional equivalence is maintained.

\subsection{Gradient-based Refined Alignment (GRA)}\label{sec:gra}

While SOA provides a robust geometric initialization, the transformation between independently trained adapters may not be strictly orthogonal. To allow more flexible alignment, we introduce a gradient-based refinement stage that relaxes the orthogonality constraint. Importantly, GRA uses the same alignment objectives as SOA, but optimizes them in the larger space of general invertible transformations. We initialize $R_i$ with the SOA solution and then refine it by gradient descent.

\noindent\textbf{Refinement Loss (A-only / B-only).}
For each non-anchor adapter $\theta_i=\{A_i,B_i\}$, we first refine the alignment by updating $R_i$ with respect to a single factor:
\begin{equation}
\label{eq:gra_ABonly}
\left\{
\begin{aligned}
\mathcal{L}_{\text{GRA}}^{\text{B}}(R_i) &= \|B_i R_i - B_0\|_F^2 , \\
\mathcal{L}_{\text{GRA}}^{\text{A}}(R_i) &= \|R_i^{-1} A_i - A_0\|_F^2 .
\end{aligned}
\right.
\end{equation}
After optimization, both $A$ and $B$ are updated according to~\Cref{equ:rot} to preserve the induced update $\Delta W$.

\noindent\textbf{Refinement Loss (Joint).}
We further consider a joint refinement that simultaneously updates both factors under a shared transformation:
\begin{equation}
\label{eq:gra_joint}
\mathcal{L}_{\text{GRA}}^{\text{J}}(R_i)
= \|B_i R_i - B_0\|_F^2 + \|R_i^{-1} A_i - A_0\|_F^2 .
\end{equation}

\noindent\textbf{Optimization.}
We perform $T$ steps of optimization using Adam to update $R_i$. Since unconstrained refinement may introduce excessive distortion, we regularize $R_i$ with $\mathcal{L}_{\mathcal{O}}=\|R_iR_i^{\top}-I\|_F^2$ to keep it near-orthogonal and maintain a well-conditioned transformation. Let $\eta$ denote the learning rate:
\begin{equation}\label{equ:opti}
    R_i^{(t+1)} \leftarrow R_i^{(t)} - \eta \nabla_{R_i} (\mathcal{L}_{\text{GRA}} + \lambda\mathcal{L}_{\mathcal{O}}),
\end{equation}
where $\lambda$ is a loss weight factor (default 1e-3). After refinement, the final aligned parameters $\tilde{\theta}_i = \{R_i^{-1} A_i, B_i R_i\}$ are used for fusion. In this way, the two-stage design combines the stability of closed-form orthogonal alignment with the flexibility of non-orthogonal refinement. Additional variants, including direct least-squares alignment and removing the orthogonality regularizer, are discussed in \Cref{app:LSA}, where we also validate the SOA initialization against direct refinement from random initialization (\Cref{app:twostage}).

\section{Experiments}
In this section, we aim to answer the following three research questions:
\textbf{RQ1:} How broadly do the proposed alignment algorithms improve the performance of diverse LoRA fusion baselines?
\textbf{RQ2:} Does changing only the factor coordinates of equivalent adapters degrade factor-space fusion, and does alignment recover it while reducing the measured factor-space misalignment?
\textbf{RQ3:} Is our method robust across different evaluation settings, including unseen tasks, layer choices, and computational overhead?

\subsection{Empirical Settings}

\noindent\textbf{Models and Benchmarks.}
To evaluate the versatility and effectiveness of our approach, we employ two distinct transformer architectures covering both decoder-only and encoder-decoder paradigms.
Specifically, we adopt \textbf{Llama-3.1-8B}~\citep{grattafiori2024llama3herdmodels} as our primary backbone for natural language understanding, and evaluate it on the GLUE benchmark~\citep{wang2018glue} as well as a suite of natural language inference (NLI) benchmarks following~\citep{stoica2025model}, which comprise multiple NLI tasks.
We include details of the benchmarks in \Cref{app:benchmark}.
In addition, following prior work~\citep{huang2024lorahub}, we employ \textbf{Flan-T5-Large}~\citep{chung2022scalinginstructionfinetunedlanguagemodels} to assess the composability of adapters on complex reasoning tasks from the Big-Bench Hard (BBH) benchmark~\citep{suzgun2022challengingbigbenchtaskschainofthought}.
For GLUE and NLI, we train one LoRA adapter per subtask and fuse the resulting pool, so these are \emph{in-family} adapter-fusion settings; BBH instead follows the LoRAHub cross-task protocol and serves as an \emph{out-of-domain} reasoning-transfer stress test. \Cref{tab:setup} summarizes the adapter pools, training source, and evaluation for each benchmark family, and we verify the method on a newer backbone (\texttt{Qwen3-0.6B}) in \Cref{app:qwen}.

\begin{table*}[t]
    \centering
    \footnotesize
    \tabcolsep=3pt
    \begin{tabular}{l|l|l|l|l}
        \toprule
        \textbf{Benchmark} & \textbf{Adapter pool} & \textbf{Training source} & \textbf{Evaluation} & \textbf{Domain} \\
        \midrule
        GLUE & one per GLUE subtask & GLUE train split & GLUE validation & in-family \\
        NLI  & one per NLI subtask & NLI train loaders & NLI test loaders & in-family \\
        BBH  & LoRAHub pool & LoRAHub few-shot & BBH zero-shot/test & out-of-domain \\
        \bottomrule
    \end{tabular}
    \caption{Experimental setup. GLUE and NLI use one trained adapter per subtask (six adapters each) on \texttt{Llama-3.1-8B}; BBH follows the LoRAHub protocol on \texttt{Flan-T5-Large} as an out-of-domain reasoning-transfer test.}
    \label{tab:setup}
\end{table*}

\noindent\textbf{Baselines.}
We compare against a diverse set of LoRA fusion baselines.
\textbf{\textit{Data-agnostic methods}} include \textbf{Simple}~\citep{wortsman2022model} and \textbf{Magnitude-Prune}.
\textbf{\textit{Data-driven methods}} include \textbf{Fisher}~\citep{matena2022merging}, \textbf{RegMean}~\citep{jin2023dataless}, \textbf{TIES}~\citep{yadav2023ties}, \textbf{DARE}~\citep{yu2024language}, \textbf{LoRAHub}~\citep{huang2024lorahub}, and \textbf{Adaptive LoRA Merge (ALM)}~\citep{miyano2025adaptive}.
In addition, we include \textbf{Git-Rebasin}~\citep{ainsworth2023git} as a permutation-based alignment baseline.
We provide detailed descriptions of all baselines in~\Cref{app:baseline}.
When a baseline does not specify merge weights, we assign equal weights to all adapters for fairness.
LoRAHub is a gradient-free method that estimates its composition weights from only a few target-task examples rather than by training on the full target dataset. Because its search still repeatedly evaluates merged models, we primarily report it on benchmarks with relatively small evaluation sets, and provide a protocol-matched leave-target-out LoRAHub comparison on GLUE/NLI in \Cref{app:lorahub}.

\begin{table*}[t]
    \centering
    \scriptsize
    \tabcolsep=2pt
    \begin{tabular}{l|cc|ccc|ccc|>{\columncolor{gray!20}}c}
        \toprule
         & \textbf{Baseline Acc.} & \textbf{+Git-Rebasin} & +\textbf{SOA(A)} & +\textbf{SOA(B)} & +\textbf{SOA(J)} & +\textbf{GRA(A)} & +\textbf{GRA(B)} & +\textbf{GRA(J)} & \textbf{Avg Impr.}\\
        \midrule
        \multicolumn{10}{c}{\textbf{Data-Agnostic Methods}} \\ \midrule
        \textbf{Simple} & 53.57 & 53.61 & 53.64 & 53.88 & 53.99 & 54.22 & \textbf{54.59} & 54.41 & +0.55 \\
        \textbf{Magnitude-Prune} & 57.95 & 60.77 & 65.82 & 64.42 & 64.21 & \textbf{66.02} & 64.71 & 65.86 & +7.22 \\
        \midrule
        \multicolumn{10}{c}{\textbf{Data-Driven Methods}} \\ \midrule
        \textbf{TIES} & 53.07 & 53.18 & 53.23 & 53.51 & 53.73 & 53.99 & 54.16 & \textbf{54.63} & +0.80 \\
        \textbf{Fisher} & 58.98 & 60.12 & 59.63 & 60.79 & 59.37 & \textbf{64.96} & 64.44 & 63.67 & +3.16 \\
        \textbf{RegMean} & 54.69 & 54.82 & 54.95 & 55.16 & 55.38 & 56.97 & \textbf{57.22} & 57.19 & +1.46 \\
        \textbf{DARE-Linear} & 53.18 & 53.71 & 55.05 & 54.15 & 54.80 & 57.54 & 57.38 & \textbf{58.52} & +3.06 \\
        \textbf{DARE-TIES} & 52.96 & 52.99 & 53.41 & \textbf{53.70} & 53.62 & 52.98 & 53.01 & 53.33 & +0.38 \\
        \textbf{ALM} & 53.68 & 53.81 & 55.30 & 54.48 & 54.72 & \textbf{56.41} & 55.34 & 55.67 & +1.64 \\
        \midrule
        \rowcolor{gray!20}
        \textbf{Avg Impr.} & / & +0.62 & +1.62 & +1.50 & +1.47 & +3.13 & +2.85 & +\textbf{3.15} & +2.29 \\
        \bottomrule
    \end{tabular}
    \caption{Performance across the GLUE benchmark. Scores are unweighted means over the six tasks, and aligned scores use the medoid anchor. SOA represents SVD-based Orthogonal Alignment; GRA represents Gradient-based Refined Alignment. (A)/(B)/(J) denote the A-only, B-only, and Joint objectives. Git-Rebasin is a permutation-based alignment baseline. Row-wise Avg Impr.\ averages the six SOA/GRA gains over Baseline Acc.; the bottom row averages each column over all eight listed fusion methods.}
    \label{tab:performance_comparison_GLUE}
\end{table*}

\begin{table*}[t]
    \centering
    \scriptsize
    \tabcolsep=2pt
    \begin{tabular}{l|cc|ccc|ccc|>{\columncolor{gray!20}}c}
        \toprule
         & \textbf{Baseline Acc.} & \textbf{+Git-Rebasin} & +\textbf{SOA(A)} & +\textbf{SOA(B)} & +\textbf{SOA(J)} & +\textbf{GRA(A)} & +\textbf{GRA(B)} & +\textbf{GRA(J)} & \textbf{Avg Impr.}\\
        \midrule
        \multicolumn{10}{c}{\textbf{Data-Agnostic Methods}} \\ \midrule
        \textbf{Simple} & 47.09 & 47.21 & 48.47 & 48.78 & 48.61 & 48.71 & 48.81 & \textbf{49.01} & +1.64 \\
        \textbf{Magnitude-Prune} & 51.02 & 51.05 & 56.37 & 54.85 & 55.50 & \textbf{56.41} & 55.31 & 56.06 & +4.73 \\
        \midrule
        \multicolumn{10}{c}{\textbf{Data-Driven Methods}} \\ \midrule
        \textbf{TIES} & 47.16 & 47.24 & 47.39 & 47.32 & 47.51 & 47.68 & \textbf{47.69} & 47.64 & +0.38 \\
        \textbf{Fisher} & 50.76 & 51.57 & 54.99 & 54.00 & 54.75 & \textbf{57.00} & 55.31 & 56.82 & +4.72 \\
        \textbf{RegMean} & 47.17 & 47.30 & 49.54 & 50.00 & 49.41 & 49.75 & \textbf{50.29} & 49.85 & +2.64 \\
        \textbf{DARE-Linear} & 47.56 & 49.64 & 51.44 & 51.69 & 51.48 & 51.24 & \textbf{52.32} & 51.71 & +4.09 \\
        \textbf{DARE-TIES} & 47.13 & 47.23 & \textbf{47.75} & 47.12 & 47.04 & 47.32 & 47.27 & 47.38 & +0.18 \\
        \textbf{ALM} & 47.11 & 47.33 & 48.37 & 48.49 & 48.41 & 48.76 & 48.80 & \textbf{49.01} & +1.53 \\
        \midrule
        \rowcolor{gray!20}
        \textbf{Avg Impr.} & / & +0.45 & +2.42 & +2.16 & +2.21 & +2.73 & +2.60 & +\textbf{2.81} & +2.49 \\
        \bottomrule
    \end{tabular}
    \caption{Performance across the NLI benchmark. Scores are unweighted means over the six tasks, and aligned scores use the medoid anchor. Row-wise Avg Impr.\ averages the six SOA/GRA gains over Baseline Acc.; the bottom row averages each column over all eight listed fusion methods.}
    \label{tab:performance_comparison_nli}
\end{table*}

\subsection{In-Domain LoRA Fusion Results (RQ1)}

To answer RQ1, we evaluate our alignment method on the GLUE and NLI benchmarks, each of which comprises multiple subtasks. For each subtask, we independently fine-tune a LoRA adapter and subsequently fuse all trained adapters into a single one. We then evaluate the fused adapter on each subtask within the corresponding benchmark.

\Cref{tab:performance_comparison_GLUE} and~\Cref{tab:performance_comparison_nli} report the average accuracy of the fused adapter across all subtasks for both benchmarks. In addition to standard fusion baselines, we also include \textbf{Adaptive LoRA Merge (ALM)} as an additional fusion baseline and \textbf{Git-Rebasin} as a permutation-based alignment baseline.

From the results, we draw the following observations:
\textbf{\textit{(i)}} Overall, both SOA and GRA improve average performance across a broad range of LoRA fusion baselines on GLUE and NLI, covering both data-agnostic and data-driven settings, with a small number of method-specific exceptions. This indicates that symmetry-induced misalignment affects multiple factor-space LoRA fusion families rather than a single baseline.
\textbf{\textit{(ii)}} Among all variants, \textbf{GRA(J)} achieves the best average performance overall on both benchmarks, showing that refining both $A$ and $B$ in a shared transformation space is the most effective configuration on average.
\textbf{\textit{(iii)}} The gains are not uniform across baselines. Larger improvements are observed for value-based baselines such as \textbf{Magnitude-Prune} and \textbf{Fisher}, while sign-based methods such as \textbf{TIES} typically benefit less. This suggests that alignment is especially important when fusion relies directly on parameter magnitudes or weighted averaging, where mismatched latent bases can more easily cause destructive interference.
\textbf{\textit{(iv)}} In aggregate, \textbf{Git-Rebasin} provides smaller gains than SOA and GRA across the two benchmarks, indicating that permutation-based alignment alone does not capture the full improvement available in LoRA factor space.
\textbf{\textit{(v)}} In general, GRA outperforms SOA on average, validating the benefit of combining closed-form orthogonal initialization with subsequent optimization-based refinement.
In addition,~\Cref{tab:anchor} reports individual NLI/Simple anchor runs, and the full six-anchor mean $\pm$ standard-deviation sweep in \Cref{app:anchor} shows that all reported all-anchor means remain above their unaligned baselines, although anchor sensitivity is non-negligible in some settings; \Cref{tab:seed} further checks training-seed variability on retrained subsets of the adapter pools.

\noindent\textbf{On the large Magnitude-Prune gain.}
Across the six SOA/GRA variants, \textbf{Magnitude-Prune} improves by an average of $+7.22$ percentage points on GLUE. This summary differs from the GRA(J) setting analyzed in \Cref{app:mp}, whose aggregate gain is $+7.91$ points (65.86 versus 57.95). Magnitude-Prune makes discrete keep-or-drop decisions based on the absolute values of entries in the LoRA factors, so it is especially sensitive to how the \emph{same} update is written: two adapters can share an identical $\Delta W$ while using differently scaled or rotated factor matrices, and a small change in representation can flip which near-threshold entries are retained. GRA preserves every source update $B_iA_i$ but can change which factor entries survive at the same sparsity, so alignment can affect the pruning decisions as well as subsequent factor composition. Its shared factor-matching objective does not directly optimize the pruned model's accuracy on each task. The task-level GRA(J) deltas are highly heterogeneous, with large gains on some tasks and decreases on others; this pattern is compatible with, but does not by itself prove, the proposed gauge-sensitivity explanation.

\subsection{Misalignment Reduction Analysis (RQ2)}

Model Soups~\citep{wortsman2022model} and Git Re-Basin~\citep{ainsworth2023git} suggest that bringing models into a shared low-error basin helps weight averaging. Our intuition is that bringing equivalent LoRA factors closer makes them easier to fuse. To answer RQ2, we first isolate the effect of factor coordinates by changing them while keeping each adapter's learned update fixed, and then measure how much alignment reduces factor-space misalignment.

\begin{table}[t]
\centering
\scriptsize
\setlength{\tabcolsep}{3pt}
\renewcommand{\arraystretch}{1.1}
\begin{tabular}{l|c}
\toprule
\textbf{Setting} & \textbf{RTE Acc. (\%)} \\
\midrule
Original adapter (reference) & 85.56 \\
Reparameterized copies + Simple & 51.99 \\
Reparameterized copies + GRA(J) & 84.84 \\
\bottomrule
\end{tabular}
\caption{Fusion of six functionally identical RTE adapters after independently changing the factor coordinates of five copies; the sixth copy is the fixed reference.}
\label{tab:rte_copies}
\end{table}

\noindent\textbf{Controlled Reparameterization.}
We reparameterize an adapter as $B_i'=B_iQ_i$ and $A_i'=Q_i^{-1}A_i$ with an invertible $Q_i$ and numerically verify that $B_i'A_i'=B_iA_i$. We first form six copies of the same RTE adapter, keep one copy as a fixed reference, and independently apply orthogonal transformations to the other five copies. As shown in \Cref{tab:rte_copies}, changing only the coordinates lowers Simple fusion accuracy from $85.56\%$ to $51.99\%$, while GRA(J) restores it to $84.84\%$. Since all six copies represent the same source update, the drop and recovery show how factor coordinates affect fusion and how alignment helps. We then independently reparameterize every adapter and layer of the original six-adapter GLUE and NLI pools with random orthogonal or general invertible (condition number 2) transformations; the selected medoid anchor is unchanged in all four settings. Relative to each method's own fused update on the original factors, the largest layer-wise deviation stays below $10^{-3}$ for SOA(J) and GRA(J) under orthogonal transformations, compared with 1.21--1.31 for Simple averaging, and drops to 0.48--0.54 under general invertible transformations, compared with 1.30--1.39, so alignment mitigates rather than eliminates coordinate sensitivity (\Cref{app:reparameterization}).

\begin{figure*}[t]
    \centering
    \includegraphics[width=0.92\linewidth]{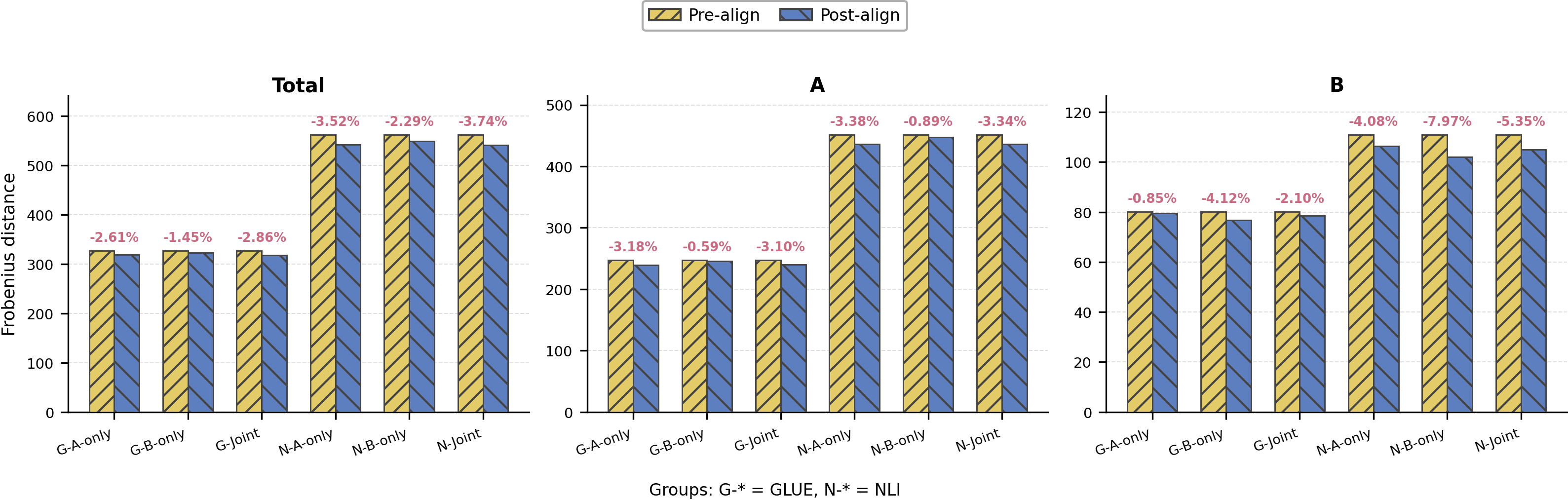}
    \caption{Compact one-row view of average Frobenius distances before and after alignment. Subplots correspond to \textit{Total}, $A$, and $B$. Within each subplot, groups `G-*` and `N-*` denote GLUE and NLI objectives, respectively; pink labels indicate percentage reduction.}
    \label{fig:frobenius_reduction_bar}
\end{figure*}

\noindent\textbf{Factor-Space Distance.} We next directly measure the degree of factor-space misalignment before and after alignment. Specifically, for each benchmark, we compute the average Frobenius distance between each non-anchor adapter and the anchor adapter, and report the reduction achieved by different alignment objectives.
\Cref{fig:frobenius_reduction_bar} visualizes the absolute distances before and after alignment on GLUE and NLI, and annotates the corresponding reduction percentages. We observe that all alignment variants reduce the discrepancy between adapters in factor space, confirming that independently trained LoRA adapters indeed exhibit measurable misalignment. Moreover, the \textbf{Joint} variant achieves the largest overall distance reduction on both benchmarks, which is consistent with its strong downstream performance in RQ1.

These results are consistent with our core motivation: although different LoRA factorizations may induce comparable weight updates, their low-rank factors can still reside in different latent bases. Our alignment method effectively reduces this discrepancy before fusion. Because the alignment objective directly minimizes this distance, its reduction is descriptive and does not by itself show that reduced distance causes the downstream gains; the controlled reparameterization above provides the more direct evidence that factor coordinates affect fusion.

\subsection{Robustness and Efficiency Analysis (RQ3)}

\noindent\textbf{Out-of-Domain Results.}
To evaluate whether the proposed alignment remains useful when none of the source adapters is trained on the evaluation task, we test on the BBH benchmark. The results are reported in~\Cref{tab:performance_comparison_bbh}.

\begin{table}[t]
\centering
\scriptsize
\setlength{\tabcolsep}{2pt}
\renewcommand{\arraystretch}{1.1}

\begin{tabular}{l|c|ccc}
\toprule
\textbf{} & \textbf{Baseline} & \textbf{+GRA(A)} & \textbf{+GRA(B)} & \textbf{+GRA(J)} \\
\midrule
\multicolumn{5}{c}{\textbf{Data-Agnostic Methods}} \\
\midrule
\textbf{Simple} & 20.65 & \textbf{23.74} & 22.82 & 20.29 \\
\textbf{MP} & 21.61 & 21.37 & \textbf{22.68} & 21.38 \\
\midrule
\multicolumn{5}{c}{\textbf{Data-Driven Methods}} \\
\midrule
\textbf{TIES} & 23.24 & \textbf{23.27} & 23.24 & 23.24 \\
\textbf{Fisher} & 23.89 & 23.89 & \textbf{23.99} & 23.93 \\
\textbf{LoRAHub} & 24.36 & \textbf{24.73} & 24.09 & 24.69 \\
\textbf{RegMean} & 23.42 & \textbf{24.62} & 24.09 & \textbf{24.62} \\
\textbf{DARE-Linear} & 24.95 & \textbf{25.16} & 24.37 & \textbf{25.16} \\
\textbf{DARE-TIES} & 23.51 & \textbf{23.74} & 23.51 & 23.70 \\
\midrule
\rowcolor{gray!20}
\textbf{Avg Impr.} & / & +0.61 & +0.40 & +0.17 \\
\bottomrule
\end{tabular}

\caption{Performance across the BBH benchmark. MP represents Magnitude-Prune.}
\label{tab:performance_comparison_bbh}
\end{table}

Overall, our alignment method still improves most fusion baselines in this out-of-domain setting, although the gains are smaller than those on GLUE and NLI. This is expected because BBH is a stress test rather than our primary target setting: it evaluates out-of-domain compositional reasoning, so the bottleneck is often source-adapter capability and domain transfer rather than factor-space mismatch alone. GRA can make the existing factor-space arithmetic more coherent, but it cannot create reasoning skills that are absent from the source adapters. We also note that the recommended variant \emph{flips} out-of-domain: \textbf{GRA(J)} is strongest in-domain (GLUE/NLI) whereas \textbf{GRA(A)} is strongest on BBH. This follows from the functional asymmetry of the two factors in $\Delta W = BA$: $A$ defines the input-side low-rank feature projection, whereas $B$ maps features to task-specific output directions. For related in-domain adapters, task-output directions remain correlated, so aligning both factors (Joint) exploits shared feature \emph{and} output structure; for out-of-domain transfer, aligning the shared feature side $A$ is more useful, while forcing the more task-specific $B$ into a shared gauge is overly restrictive. Nevertheless, the consistent improvements suggest that factor-space misalignment remains relevant beyond in-domain fusion.

\begin{figure*}[t] 
    \centering
    \includegraphics[width=0.9\linewidth]{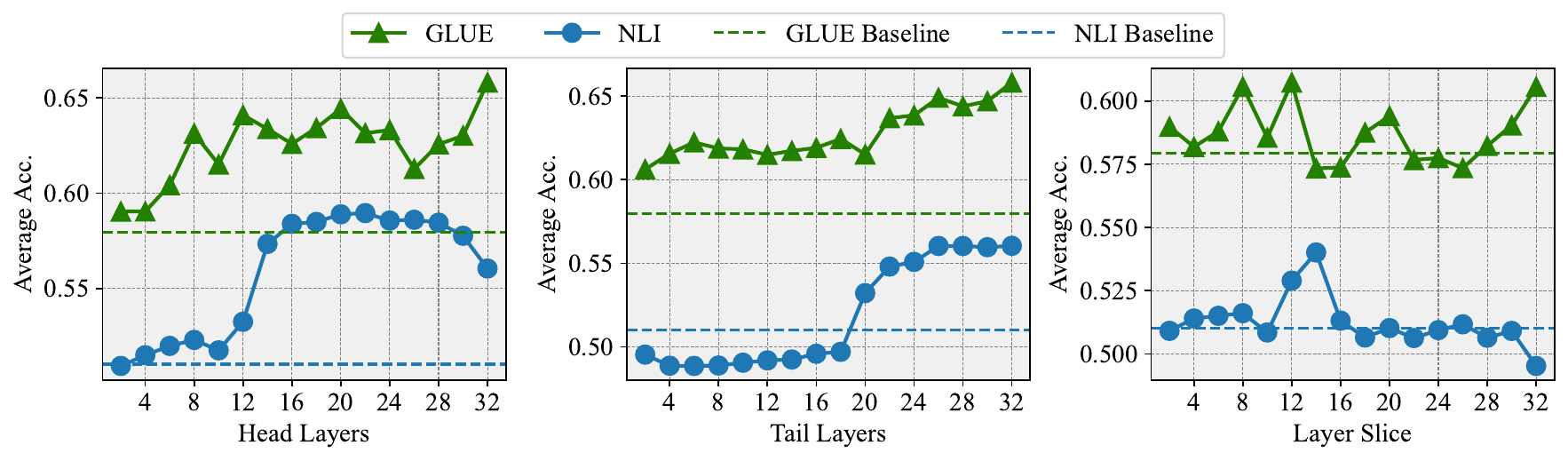}
    \caption{Partial layer alignment analysis on the GLUE and NLI benchmarks. Alignment is applied to specific subsets of Transformer layers while keeping the fusion pipeline unchanged, including head layers (left), tail layers (middle), and disjoint two-layer slices (right).}
    \label{fig:pla}
\end{figure*}

\noindent\textbf{Partial Layer Alignment.}
To study whether alignment is equally important across model depth, we conduct three partial-alignment experiments under the magnitude-prune baseline: head-layer alignment, tail-layer alignment, and disjoint layer-slice alignment. \Cref{fig:pla} reports the results. We find that aligning deeper layers generally leads to larger gains than aligning shallow layers, suggesting that high-level task-specific representations are more sensitive to factor-space misalignment. At the same time, the layer-slice analysis shows that the contribution of alignment is highly non-uniform across layers.

\begin{table}[t]
    \centering
    \scriptsize
    \setlength{\tabcolsep}{2pt}
    \renewcommand{\arraystretch}{1.1}
    \aboverulesep=0pt
    \belowrulesep=0pt
    \begin{tabular}{l|ccc}
    \toprule
     & GLUE & NLI & BBH \\
    \midrule
    SOA & 0.30 & 0.36 & 2.79 \\
    GRA & 3.14 & 6.36 & 24.36 \\
    \hline
    Simple & 0.02 & 0.01 & 0.05 \\
    Magnitude-Prune & 2.24 & 2.35 & 27.38 \\
    DARE-Linear & 1.80 & 2.36 & 16.86 \\
    TIES & 6.41 & 6.46 & 22.15 \\
    DARE-Ties & 2.48 & 2.02 & 19.95 \\
    RegMean & 0.25 & 0.43 & 1.22 \\
    Fisher & 0.18 & 0.33 & 0.89 \\
    \hline
    Evaluation & 1472.05 & 1800.49 & 868.84 \\
    \bottomrule
    \end{tabular}
    \caption{Avg runtime in seconds.}
    \label{tab:time}
\end{table}

\noindent\textbf{Time Overhead.}
Finally, we report the average runtime of different stages in the fusion pipeline in~\Cref{tab:time}, including alignment, fusion, and downstream evaluation. 
The results show that both SOA and GRA introduce only minor additional cost compared with the overall evaluation time. 
Alignment requires only low-rank singular value decompositions and a short refinement over rank-$r$ transforms; its per-layer cost grows linearly with the layer dimensions $d+k$ and polynomially with the rank $r$, and it never materializes the $d\times k$ update $\Delta W$. 
Because alignment is performed once before deployment, the resulting factors can be cached and reused across downstream fusion queries, amortizing the added work while leaving inference latency unchanged. As \Cref{tab:time} shows, both alignment stages remain inexpensive relative to downstream evaluation.
\section{Related Work}

\noindent\textbf{LoRA Fusion.}
Prior work reduces interference between independently trained adapters along three lines: reweighting and sparsification~\citep{yadav2023ties,miyano2025adaptive,xiao2024lm}, subspace factorization~\citep{zheng2025decouple,zhang2025unraveling,stoica2025model}, and modular composition of rank-1 units~\citep{huang2024lorahub,su2025tensorized,zhao2025merging}.
These decide \emph{how} to combine factors; we instead fix \emph{where} the combination happens, so our alignment is a preprocessing step compatible with any factor-space fusion rule. Because the reparameterization preserves each source update $\Delta W_i$ exactly, the alignment can precede reweighting, sparsification, subspace factorization, or rank-wise selection without changing the underlying fusion rule. It does not target training-time orthogonality~\citep{zhang2025lori} or fusion that sees only the materialized update $\Delta W$~\citep{stoica2025model}; see \Cref{sec:limitations} and \Cref{app:relwork}.

\noindent\textbf{Parameter Space Symmetry.}
Permutation invariance~\citep{entezari2022role,ainsworth2023git} motivates weight-matching procedures that place models in a common gauge before averaging~\citep{singh2020model,imfeld2024transformer}, which recent work extends from discrete matchings to continuous rotations~\citep{zhang2025beyond,zhao2025symmetry}. Unlike these whole-model alignments, LoRA admits an internal change-of-basis symmetry: for any invertible $R$, $BA=(BR)(R^{-1}A)$. We exploit this exact function-preserving freedom to align only the rank-$r$ latent bases of already-trained adapters before factor-space fusion; \Cref{app:relwork} gives the extended discussion.
\section{Conclusions}
In this work, we identify latent subspace misalignment arising from low-rank decomposition symmetry as a fundamental challenge in LoRA fusion. To address this issue, we introduce a symmetry-aware pre-fusion alignment framework that aligns independently trained LoRA adapters into a shared geometric basis before fusion. The proposed approach is lightweight, fusion-agnostic, and preserves adapter functionality. Empirical results across diverse benchmarks demonstrate broad average improvements from enforcing geometric correspondence before fusion. More broadly, treating low-rank non-identifiability as an explicit gauge-selection problem offers a general lens on when and why factor-space fusion succeeds, and may guide future alignment-aware merging methods. We discuss the scope and limitations of our framework in \Cref{sec:limitations}.

\section*{Software and Data}
We provide the implementation of our alignment framework at \codeurl. Implementation details, including the backbone models, LoRA hyperparameters, and alignment/refinement settings, are given in \Cref{app:impl}. The benchmark subtasks and adapter pools are described in \Cref{app:benchmark} and summarized in \Cref{tab:setup}, and all baselines are detailed in \Cref{app:baseline}. Full proofs of \Cref{prop:lora_sym}, \Cref{thm:soa_opt_abonly}, \Cref{thm:soa_opt_joint}, and \Cref{prop:singular_crossing} are provided in \Cref{sec:proof}.

\section*{AI Use Statement}
In this work, we did not use generative AI tools for any research task that requires disclosure. Specifically, we have not used generative AI tools to develop theoretical models or conceptual frameworks, to formulate mathematical claims, to provide critical ingredients for proving mathematical claims or to assist in the writing of proofs, to propose or refine hypotheses, to design or provide feedback on our research methodology or experiments, to interpret experimental results, or to implement the proposed SOA/GRA methods; generating synthetic data sets, cleaning and reformatting data sets, assisting with translation, and supporting qualitative and thematic data analysis are not applicable to this work. Our use of generative AI tools (ChatGPT and Claude) was confined to preparing the manuscript: identifying and summarizing related literature, creating and modifying figures, drafting and editing parts of the manuscript for readability, and suggesting the structure of the paper. We have reviewed all AI-assisted work: all literature identified with AI assistance was read and verified by the authors; every AI-edited passage was checked against the intended technical content; and all experimental numbers, tables, and figures reported in this paper were produced by our own implementation and verified by the authors. The full proofs of our theoretical results, given in \Cref{sec:proof}, were derived and written by the authors. We take responsibility for the final content of this work, including text, claims or artifacts produced with the aid of generative AI.

\section*{Impact Statement}
This paper studies symmetry-aware parameter alignment for improving the fusion of independently trained LoRA adapters. The proposed framework operates purely at the parameter level and does not introduce new training data, modify model outputs, or alter the inference behavior of individual adapters. While we acknowledge the importance of responsible use of large language models, we do not foresee that the techniques presented in this work pose significant ethical concerns or negative societal impacts.

\bibliographystyle{icml2027}
\bibliography{references}

\newpage
\appendix
\onecolumn
\section*{\Large{Appendix}}
\startcontents[appendices]
\printcontents[appendices]{}{1}{\setcounter{tocdepth}{2}}
\newpage

\section{Limitations}
\label{sec:limitations}
Our method has two main limitations, which also delineate its intended scope. First, our alignment requires the target and anchor factors to have matching shapes, which precludes its direct use for fusing LoRA adapters of different ranks. Second, and more fundamentally, our framework is designed for \emph{factor-space} LoRA fusion: it requires explicit access to the low-rank factors $A$ and $B$ before fusion, and applies the LRD-preserving reparameterization $(B_iR_i, R_i^{-1}A_i)$ to select a shared reference gauge. Consequently, it is not directly applicable to fusion pipelines that operate solely on the merged update $\Delta W$; once a pipeline collapses an adapter into $\Delta W$ and no longer exposes $A$/$B$, the corresponding gauge-alignment problem must be reformulated in update space, which we leave to future work. We also emphasize that the reference adapter defines a shared gauge for fusion rather than a globally canonical basis for all adapters: the optimization reduces, but does not necessarily eliminate, the factor-space mismatch caused by low-rank non-identifiability.

\section{Notation and Symbols}
\label{app:notation}
We summarize the notation used throughout the paper in \Cref{tab:notation}.

\begin{table}[h!]
\centering
\small
\setlength{\tabcolsep}{5pt}
\renewcommand{\arraystretch}{1.08}
\begin{tabular}{@{}llp{0.62\linewidth}@{}}
\toprule
\textbf{Symbol} & \textbf{Domain} & \textbf{Meaning} \\
\midrule
$W_0$ & $\mathbb{R}^{d\times k}$ & Frozen pre-trained weight matrix of a target layer. \\
$\Delta W$ & $\mathbb{R}^{d\times k}$ & Low-rank weight update induced by a LoRA adapter, $\Delta W = BA$. \\
$B,\ A$ & $\mathbb{R}^{d\times r},\ \mathbb{R}^{r\times k}$ & The two low-rank LoRA factors: $A$ is the input-side down projection and $B$ the output-side up projection. \\
$r$ & integer & LoRA rank, with $r\ll\min(d,k)$. \\
$d,\ k$ & integer & Output and input dimensions of the target layer. \\
$x,\ h$ & vector & Input activation to the layer and the resulting output. \\
$\theta_i=\{A_i,B_i\}$ & adapter & The $i$-th task-specific LoRA adapter (module). \\
$N$ & integer & Number of task-specific adapters to be fused. \\
$\theta_0$ & adapter & Anchor (reference) adapter selected by the medoid rule. \\
$\theta_f$ & adapter & Fused adapter produced by the fusion function. \\
$f(\cdot)$ & mapping & Fusion function combining a set of adapters into one. \\
$R$ & $\mathbb{R}^{r\times r}$ & Invertible reparameterization / alignment transform on the rank-$r$ space. \\
$R^{-1},\ R^{\top}$ & $\mathbb{R}^{r\times r}$ & Inverse and transpose of $R$ (equal when $R$ is orthogonal). \\
$\tilde B,\ \tilde A$ & matrix & Reparameterized factors $\tilde B = BR$, $\tilde A = R^{-1}A$, preserving $\Delta W$. \\
$\mathcal{O}(r)$ & set & Orthogonal group $\{R\in\mathbb{R}^{r\times r}\mid R^{\top}R=I\}$. \\
$I$ & $\mathbb{R}^{r\times r}$ & Identity matrix. \\
$M,\ M_{\mathrm{joint}}$ & $\mathbb{R}^{r\times r}$ & Correlation matrices for the A/B-only and joint SOA objectives. \\
$U\Sigma V^{\top}$ & factorization & Singular value decomposition of the correlation matrix. \\
$R_i^{*}=UV^{\top}$ & $\mathcal{O}(r)$ & Closed-form optimal orthogonal alignment for adapter $i$. \\
$\|\cdot\|_F$ & scalar & Frobenius norm. \\
$\mathcal{L}_{\text{GRA}}^{\text{A}},\ \mathcal{L}_{\text{GRA}}^{\text{B}},\ \mathcal{L}_{\text{GRA}}^{\text{J}}$ & scalar & GRA refinement losses (A-only, B-only, and joint). \\
$\mathcal{L}_{\mathcal{O}}=\|RR^{\top}-I\|_F^2$ & scalar & Orthogonality regularizer keeping $R$ near-orthogonal. \\
$\lambda$ & scalar & Weight of the orthogonality regularizer (default $10^{-3}$). \\
$\eta$ & scalar & Learning rate used in GRA gradient descent. \\
$T$ & integer & Number of GRA refinement steps. \\
$\tilde\theta_i=\{R_i^{-1}A_i,\,B_iR_i\}$ & adapter & Final aligned adapter used for fusion. \\
\bottomrule
\end{tabular}
\caption{Summary of frequently used notation.}
\label{tab:notation}
\end{table}

\FloatBarrier
\section{Extended Related Work}
\label{app:relwork}

\noindent\textbf{LoRA Fusion}
Fusing multiple LoRA adapters enables a model to combine skills from different fine-tuned experts, but a key challenge is interference between their parameters. 
Directly summing LoRA updates trained on diverse tasks can cause performance degradation, especially when their weight magnitudes differ widely~\citep{zhang2025unraveling}. 
Recent work has proposed various strategies to mitigate such conflicts:
(1) Reweighting and sparsification~\citep{yadav2023ties,jang2023personalized,miyano2025adaptive,liang2025thanora,xiao2024lm}. These methods compute the importance of LoRA parameters and prune conflicting directions to address interference when combining the adapters.
(2) Subspace factorization~\citep{zheng2025decouple,zhang2025unraveling,tang2026put,stoica2025model}. Approaches based on subspace factorization explicitly enforce null-space projections so that task information occupies minimally overlapping subspaces before fusion.
(3) Modular composition~\citep{huang2024lorahub,su2025tensorized,zhao2025each,zhao2025merging}. This type of technique treats rank-1 components as composable units, clustering, retrieving, or routing them to assemble a merged adapter with selective rank-wise activation.
Complementary strategies such as ICM-Fusion~\citep{shao2025icm} leverage in-context meta-optimization to balance conflicting LoRA update directions across tasks. 
Together, these lines of work highlight three pillars for LoRA fusion: scale calibration (to avoid domination), geometric disentanglement (to reduce overlap), and modularity (to enable selective composition).
Our method is orthogonal to and compatible with these directions: it operates in the LoRA factor space with explicit access to $A$ and $B$, and can be applied as a preprocessing step for any factor-space fusion rule. In contrast, methods that alter adapter construction at training time (e.g., LoRI~\citep{zhang2025lori}, which trains task adapters toward approximately orthogonal update subspaces) or fuse only through the materialized update $\Delta W$ (e.g., KnOTS~\citep{stoica2025model}) target a different geometric object; because our reparameterization preserves each $\Delta W_i$ exactly, it neither conflicts with such training-time orthogonality nor addresses pure $\Delta W$-space fusion (see \Cref{sec:limitations} and \Cref{app:lori}).
A related distinction concerns retrieval- and routing-based composition. Pipelines that first select a subset of adapters and then combine them through their low-rank factors, such as LoraRetriever~\citep{zhao-etal-2024-loraretriever}, still expose $A$ and $B$ at fusion time and therefore fall within our scope; we verify this in \Cref{app:retriever}. By contrast, approaches that keep adapters separate and combine only their outputs through learned gating, such as Mixture of LoRA Experts~\citep{wu2024mixture} and LoRA on the Go~\citep{lee-etal-2026-lora}, never perform factor-space arithmetic, so they lie outside the applicable scope rather than acting as competing baselines.

\noindent\textbf{Parameter Space Symmetry}
Parameter space symmetry refers to specific transformations of neural network weights that preserve the model's functionality. 
Beyond classical invariances such as rescaling~\citep{neyshabur2015path,badrinarayanan2015symmetry,du2018algorithmic,meng2019g,kunin2021neural} and translation~\citep{kunin2021neural}, which illuminate optimization geometry and have been used to stabilize training dynamics~\citep{zhao2022symmetry,zhao2023symmetries,zhao2024improving,ziyin2024parameter}, a critical form of symmetry for merging is permutation invariance~\citep{brea2019weight,simsek2021geometry,entezari2022role,ainsworth2023git}, where neurons are reindexed without changing the realized function. 
This observation motivates weight-matching procedures that reorder units or features to place models in a common gauge before averaging \citep{wang2020federated,singh2020model,imfeld2024transformer,navon2024equivariant}. 
Recent work extends from discrete to continuous alignments: rotation-based methods~\citep{zhang2025beyond,zhao2025symmetry} learn orthogonal changes of basis for attention layers in Transformers.
Optimal-transport alignments cast neuron correspondence as a transport problem that yields soft or hard matchings prior to fusion~\citep{imfeld2024transformer}. 
In parallel, neural functionals and metanetworks develop permutation equivariant operators that act directly on weights to compose models across architectures~\citep{navon2024equivariant,zhou2023neural,zhou2023permutation,lim2024graph,tran2025equivariant}. 
In this paper, we perform symmetry-aware matching by aligning LoRA bases in the symmetry class before composition, thereby reducing interference in merging.

\section{Experimental Details}
\label{app:impl}
\subsection{Implementation Details}
\noindent\textbf{Platform.}
Our implementation is based on Python 3.11 and Pytorch 2.7.1. All fine-tuning, alignment, and LoRA fusion processes are conducted on a cluster equipped with 4 Nvidia A100 80GB GPUs.

\noindent\textbf{Fine-tuning and Alignment.}
For each downstream task, we train task-specific LoRA adapters~\citep{hu2022lora} with rank $r=16$, $\alpha=16$, and dropout $0.05$.
Fine-tuning is conducted for up to 3 epochs (or equivalent steps depending on the dataset size) with a learning rate of $1\mathrm{e}{-4}$ and a batch size of 16.
After training, we apply the proposed pre-fusion alignment framework.
We align all remaining adapters toward the anchor using SOA followed by GRA for 100 steps with a learning rate of $1\mathrm{e}{-5}$.
Aligned main-paper results use the medoid anchor (the adapter with the smallest mean Frobenius distance to the rest) as a fixed, data-free gauge. For the sensitivity analysis in \Cref{app:anchor}, we repeat the same alignment for every anchor choice and report the mean $\pm$ standard deviation over all six anchors.
To validate the role of initialization, we additionally compare against direct gradient-based refinement from random initialization.
Besides downstream task performance, we also analyze factor-space misalignment before and after alignment, anchor sensitivity, layer-wise effects, and computational overhead.

\noindent\textbf{Full Procedure.}
\Cref{alg:main} states the complete pre-fusion alignment procedure, covering anchor selection, the closed-form SOA stage, the GRA refinement loop, and the final LRD-preserving reparameterization applied to each non-anchor adapter.

\begin{algorithm*}[t]
\caption{Pre-fusion Alignment for LoRA Fusion}
\label{alg:main}
\begin{algorithmic}[1]
\REQUIRE $N$ LoRA adapters $\{\theta_i\}_{i=0}^{N-1}$ where $\theta_i = \{A_i, B_i\}$.
\REQUIRE Anchor index $k$ (default: the medoid adapter, i.e.\ $\arg\min_k \frac{1}{N-1}\sum_{j\neq k}\|\theta_j-\theta_k\|_F$), Alignment Mode (Joint/A-only/B-only).
\REQUIRE Refinement steps $T$ (default: 100), Learning rate $\eta$ (default: 1e-5), Loss weight $\lambda$ (default: 1e-3).
\ENSURE Aligned set of LoRA adapters $\{\theta_k\} \cup \{\tilde{\theta}_i\}_{i \neq k}$.

\STATE Switch anchor parameters $\theta_0, \theta_k \leftarrow \theta_{k}, \theta_0$.
\FOR{$i = 1$ to $N-1$}
    \STATE \textbf{// Stage 1: Geometric Alignment (SOA)}
    \IF{mode is Joint}
        \STATE $M \leftarrow B_i^{\top} B_0 + A_i A_0^{\top}$
    \ELSIF{mode is A-only}
        \STATE $M \leftarrow A_i A_0^{\top}$
    \ELSIF{mode is B-only}
        \STATE $M \leftarrow B_i^{\top} B_0$
    \ENDIF
    \STATE Compute SVD: $U, \Sigma, V^{\top} \leftarrow \text{SVD}(M)$
    \STATE Initialize rotation: $R_i \leftarrow U V^{\top}$
    
    \STATE \textbf{// Stage 2: Refined Alignment (GRA)}
    \FOR{$t = 1$ to $T$}
        \IF{mode is Joint}
            \STATE $\mathcal{L} \leftarrow \| B_i R_i - B_0 \|_F^2 + \| R_i^{-1} A_i - A_0 \|_F^2$
        \ELSIF{mode is A-only}
            \STATE $\mathcal{L} \leftarrow \| R_i^{-1} A_i - A_0 \|_F^2$
        \ELSIF{mode is B-only}
            \STATE $\mathcal{L} \leftarrow \| B_i R_i - B_0 \|_F^2$
        \ENDIF
        \STATE Update $R_i \leftarrow R_i - \eta \nabla_{R_i} (\mathcal{L} + \lambda\|R_iR_i^{\top}-I\|_F^2)$
    \ENDFOR
    
    \STATE \textbf{// Apply Transformation}
    \STATE Update $\tilde{B}_i \leftarrow B_i R_i$, $\tilde{A}_i \leftarrow R_i^{-1} A_i$
\ENDFOR
\STATE Switch anchor parameters $\theta_0, \theta_k \leftarrow \theta_{k}, \theta_0$
\end{algorithmic}
\end{algorithm*}

\FloatBarrier
\subsection{Benchmarks}\label{app:benchmark}
\subsubsection{GLUE}
We select the following six subtasks from the GLUE benchmark.\footnote{\scriptsize\url{https://huggingface.co/datasets/nyu-mll/glue}} 

\noindent\textbf{CoLA} (Corpus of Linguistic Acceptability).  
A binary classification task that evaluates whether a given sentence is grammatically acceptable in English.

\noindent\textbf{MNLI} (Multi-Genre Natural Language Inference).  
A natural language inference task that determines whether a premise entails, contradicts, or is neutral with respect to a hypothesis across multiple text genres.

\noindent\textbf{MRPC} (Microsoft Research Paraphrase Corpus).  
A paraphrase identification task that judges whether two sentences are semantically equivalent.

\noindent\textbf{QNLI} (Question-answering Natural Language Inference).  
A sentence-pair classification task that determines whether a given sentence contains the answer to a corresponding question.

\noindent\textbf{RTE} (Recognizing Textual Entailment).  
A binary entailment task that predicts whether a hypothesis can be inferred from a premise.

\noindent\textbf{SST-2} (Stanford Sentiment Treebank).  
A sentiment analysis task that classifies sentences into positive or negative sentiment.

\subsubsection{NLI}
In addition to the following three subtasks, we also incorporate MNLI, QNLI, and RTE tasks from the GLUE benchmark. 

\noindent\textbf{SciTail} (Science Textual Entailment).\footnote{\scriptsize\url{https://huggingface.co/datasets/allenai/scitail}}  
A natural language inference task derived from science question–answer pairs, where the model predicts whether a premise entails a hypothesis in a scientific context.

\noindent\textbf{SICK} (Sentences Involving Compositional Knowledge).\footnote{\scriptsize\url{https://huggingface.co/datasets/RobZamp/sick}}   
An NLI dataset that evaluates entailment relations between sentence pairs, with a focus on compositional semantics and logical reasoning.

\noindent\textbf{SNLI} (Stanford Natural Language Inference).\footnote{\scriptsize\url{https://huggingface.co/datasets/stanfordnlp/snli}}   
A large-scale natural language inference benchmark that classifies sentence pairs into entailment, contradiction, or neutral.

\subsection{Baselines} \label{app:baseline}
\noindent\textbf{Simple} (Arithmetic Average).  
A simple merging baseline that directly averages the LoRA weight updates across adapters.

\noindent\textbf{Magnitude-Prune} (Magnitude-based Pruning).  
A data-agnostic method that prunes low-magnitude LoRA updates and merges the remaining parameters.

\noindent\textbf{TIES} (TrIm, Elect Sign \& Merge).  
A merging algorithm that trims small updates, resolves sign conflicts, and merges aligned parameters.

\noindent\textbf{DARE} (Drop And Rescale).  
A method that randomly drops a fraction of updates and rescales the rest to reduce interference before merging.

\noindent\textbf{Fisher} (Fisher-Weighted Averaging).  
An importance-weighted fusion approach that averages parameters using Fisher information as weights.

\noindent\textbf{RegMean} (Regression Mean).  
A fusion method that solves for layer-wise merge coefficients via regression to best match model outputs.

\noindent\textbf{LoRAHub}.  
A dynamic composition method that learns task-specific weights to combine multiple LoRA adapters from a few examples.

\noindent\textbf{ALM} (Adaptive LoRA Merge).  
A method that tunes the per-adapter merge weights on a small amount of target-task data and prunes low-contribution parameters, so that the merged adapter adapts to the target distribution rather than using fixed uniform coefficients.

\noindent\textbf{Git-Rebasin}.  
A permutation-based alignment baseline that searches for a permutation of hidden units bringing one model into correspondence with another before averaging. We apply it to the LoRA factors so that it plays the same pre-fusion alignment role as SOA and GRA, which lets us isolate the gain from permutation matching alone.

\FloatBarrier
\section{Additional Experiments}\label{app:LSA}
\subsection{Least-Square Alignment (LSA)}
\subsubsection{Method}
In~\Cref{sec:gra}, we employ gradient descent to explicitly reduce the discrepancy between two LoRA adapters in the parameter space. 
In this section, we attempt to derive a closed-form solution to the corresponding optimization problem.
Specifically, for the joint objective, the loss function in~\Cref{eq:gra_joint} is transferred into: 
\begin{align}
    \min_{R} & (||R^{-1}A - A_0||^2_F+||BR - B_0||^2_F),\\
    \text{s.t. } & R\in\mathbb{R}^{r\times r}, \text{det}(R)\neq 0.
\end{align}
Where $\theta_0=\{A_0, B_0\}$ represents the anchor LoRA adapter. 
Unfortunately, the above objective does not admit a closed-form solution in the general case. Consequently, following the design philosophy of the A-only and B-only variants in the main text, we decompose it into two sub-objectives (LSA(A) and LSA(B)) and analyze them individually.
In such cases, the optimal solution to LSA(A) is obtained directly via a least-squares formulation:
\begin{equation}
R^{*}
= \left( A_0 A^{\top} (A A^{\top})^{-1} \right)^{-1}.
\end{equation}
Similarly, we obtain the optimal $R^{*}$ for LSA(B) as follows:
\begin{equation}
R^{*} = (B^{\top} B)^{-1} B^{\top} B_0 .
\end{equation}
\noindent\textbf{Rescaling.}
Meanwhile, since we remove the orthogonality constraint on $R$, the Frobenius norms $\|\tilde{A}\|_F$ and $\|\tilde{B}\|_F$ are no longer guaranteed to equal $\|A\|_F$ and $\|B\|_F$, respectively. 
To prevent the transformation from introducing imbalanced scaling effects on matrices $A$ and $B$, we further incorporate an explicit rescaling step. Specifically, we multiply $R$ and divide $R^{-1}$ by a common scaling factor to ensure that their rescaled norms are equal, i.e.,
\begin{equation}
\tilde{R} = \alpha R, \qquad \tilde{R}^{-1} = \alpha^{-1} R^{-1},
\end{equation}
where the scaling factor $\alpha$ is chosen such that
\begin{equation}
\|\tilde{R}\|_F = \|\tilde{R}^{-1}\|_F,
\end{equation}
which yields
\begin{equation}
\alpha = \sqrt{\frac{\|R^{-1}\|_F}{\|R\|_F}}.
\end{equation}

We denote this variant as Least-Squares Alignment with Rescaling (LSAR). 

\subsubsection{Empirical Results}
\begin{figure}[H]
    \centering
    \includegraphics[width=0.77\linewidth]{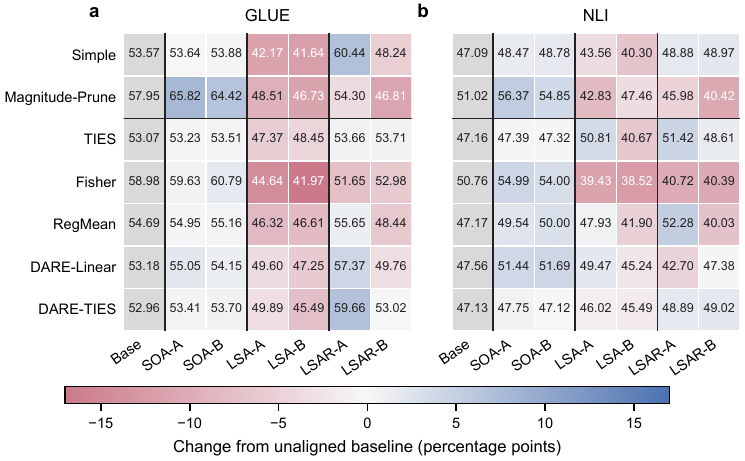}
    \caption{SOA, unconstrained LSA, and rescaled LSAR on GLUE and NLI. Cell text gives absolute accuracy; the gray Base column gives the unaligned score, and color gives each aligned cell's percentage-point change from it. SOA is generally stable, whereas unconstrained LSA often degrades performance and LSAR recovers only a subset of settings.}
    \label{fig:lsa_heatmap}
\end{figure}

\Cref{fig:lsa_heatmap} reports the results of extending SOA to the least-squares alignment (LSA) and its rescaled variant (LSAR). Each cell retains the absolute accuracy while color encodes the change from the corresponding unaligned baseline.
\textbf{\textit{(i)} Non-orthogonality alone is unstable.}
Compared with the generally more reliable SOA results, directly relaxing the orthogonality constraint (LSA) frequently causes substantial performance degradation across both benchmarks. This indicates that the extra degrees of freedom in $R$ tend to introduce uncontrolled scaling and conditioning, which disrupts the balance of the low-rank factors and harms fusion.
\textbf{\textit{(ii)} Rescaling is essential to unlock LSA.}
We observe that the \emph{A-only} variant yields improvements only on a subset of baselines, while the \emph{B-only} variant exhibits severe and inconsistent degradation. This asymmetry indicates that LSA alone fails to address a fundamental issue. Incorporating rescaling (LSAR) largely mitigates these failures and often recovers or surpasses the gains of SOA, suggesting that the main bottleneck of LSA is the scale imbalance induced by unconstrained \(R\) and \(R^{-1}\).
\textbf{\textit{(iii)} A-side alignment remains the dominant contributor.}
Across GLUE and NLI, the A-only variants are generally more effective than the B-only ones under non-orthogonal transformations, implying that correcting misalignment in the input-side latent subspace is the primary driver of fusion quality, whereas adjusting output projections alone is comparatively insufficient.

\FloatBarrier
\subsection{Ablation Study}
\begin{figure}[H]
    \centering
    \includegraphics[width=0.77\linewidth]{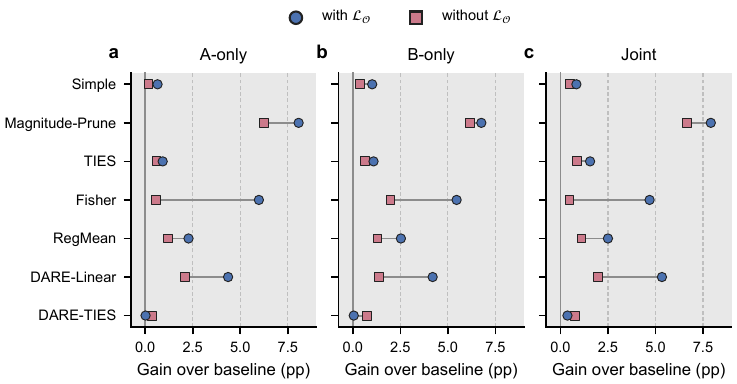}
    \caption{Effect of the orthogonality regularizer $\mathcal{L}_{\mathcal{O}}$ in GRA. Each row compares gains over the same unaligned GLUE baseline with and without the regularizer. The regularized objective is better in 18 of 21 method--objective settings; the three exceptions are all DARE-TIES variants.}
    \label{fig:orthogonality_ablation}
\end{figure}

In this section, we examine the contribution of the orthogonality loss term $\mathcal{L}_{\mathcal{O}}=\|R_iR_i^{\top}-I\|_F^2$. 
Specifically, we conduct an ablation study by directly optimizing the transformation $R_i$ with:
\begin{equation}
    R_i^{(t+1)} \leftarrow R_i^{(t)} - \eta \nabla_{R_i} \mathcal{L}_{\text{GRA}},
\end{equation}
where $\eta$ represents the learning rate. \Cref{fig:orthogonality_ablation} reports the ablation performance on the GLUE benchmark as gains over each unaligned fusion baseline.
From the results, we make the following observations:
\textbf{\textit{(i)}}
In most cases, incorporating $\mathcal{L}_{\mathcal{O}}$ leads to performance improvements, underscoring the importance of orthogonality regularization.
\textbf{\textit{(ii)}}
Even without $\mathcal{L}_{\mathcal{O}}$, all reported variants outperform their unaligned baselines and most outperform the corresponding SOA result in~\Cref{fig:lsa_heatmap}, providing descriptive evidence for the $\mathcal{L}_{\mathrm{GRA}}$ loss design in~\cref{eq:gra_ABonly} and~\cref{eq:gra_joint}.

\subsection{Two-Stage Design Validation: SOA Initialization vs.\ Random Initialization}
\label{app:twostage}

We investigate the benefit of the proposed two-stage design. In particular, we compare our default \textbf{GRA} initialization strategy (starting from the SOA solution) against a variant that directly performs gradient-based refinement from random initialization, denoted as \textbf{GRA$_{\text{RI}}$}.

\begin{figure}[H]
    \centering
    \includegraphics[width=0.77\linewidth]{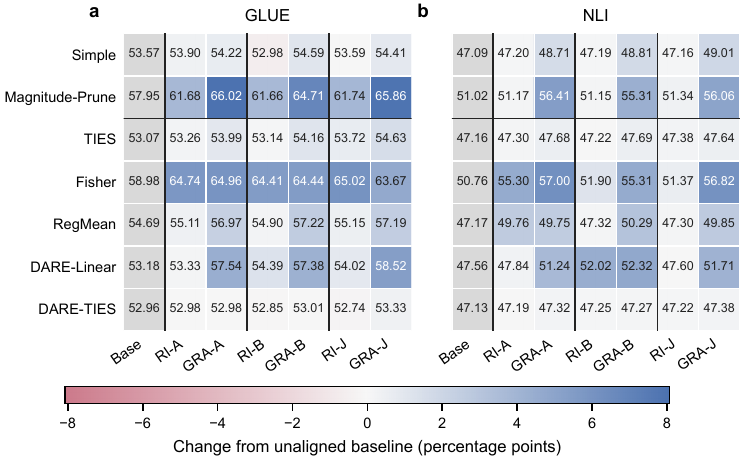}
    \caption{Randomly initialized refinement (RI) versus SOA-initialized GRA on GLUE and NLI. Cell text gives absolute accuracy; the gray Base column gives the unaligned score, and color gives each refinement cell's percentage-point change from it. Across the 42 reported cells, SOA initialization is higher in 39, tied in one, and lower in two.}
    \label{fig:two_stage_heatmap}
\end{figure}

\Cref{fig:two_stage_heatmap} reports the comparison on GLUE and NLI. Direct optimization from random initialization can already improve some fusion baselines, indicating that non-orthogonal refinement itself can be beneficial. SOA-initialized GRA gives a higher reported score in 39 of 42 method--objective comparisons, ties once, and is lower twice; its average gain is larger for every benchmark and objective. These results support the practical benefit of resolving the dominant orthogonal mismatch in closed form before refinement, without claiming that SOA initialization wins every individual setting. We further compare the alignment losses reached from the two initializations and examine the transformation space between the two solutions.

\noindent\textbf{Alignment Loss under the Two Initializations.}
SOA uses factor-matching information to initialize GRA. To complement the downstream comparison above, we compare SOA and random orthogonal initialization under identical optimization settings (\Cref{tab:init_loss}). Both initializations are orthogonal, with condition number 1. SOA starts with a lower alignment loss and retains this advantage on both benchmarks within the tested optimization budget.

\begin{table}[t]
    \centering
    \small
    \setlength{\tabcolsep}{12pt}
    \renewcommand{\arraystretch}{1.1}
    \begin{tabular}{@{}llrr@{}}
    \toprule
    Benchmark & Initialization & Initial loss & Final loss \\
    \midrule
    NLI & SOA & 0.02326 & 0.02319 \\
    NLI & Random orthogonal & 0.02468 & 0.02463 \\
    \midrule
    GLUE & SOA & 0.01495 & 0.01484 \\
    GLUE & Random orthogonal & 0.01578 & 0.01575 \\
    \bottomrule
    \end{tabular}
    \caption{Initial and final measured alignment losses under identical settings. Final values refer to the tested optimization budget.}
    \label{tab:init_loss}
\end{table}

\begin{figure}[H]
    \centering
    \includegraphics[width=0.80\linewidth]{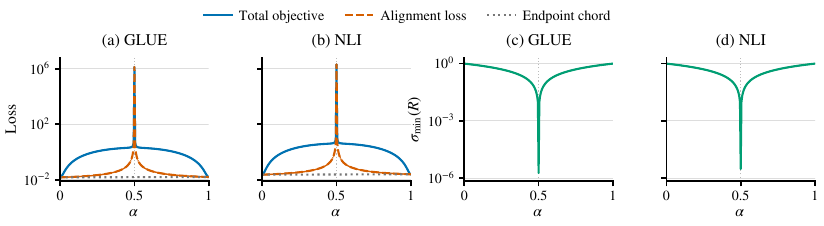}
    \vspace{-3mm}
    \caption{Interpolation between SOA- and random-initialized GRA solutions. (a,b) GLUE and NLI losses with the endpoint total-loss chord as a reference; (c,d) minimum singular values across interpolated matrices. Each measured curve connects all 201 samples (dots).}
    \label{fig:r_loss_barrier}
\end{figure}

\noindent\textbf{Interpolation between the Two Solutions.}
The GRA optimization objective is highly nonconvex. We examine one source of this nonconvex geometry by analyzing the loss along a straight-line path between the two optimized solutions. For each non-anchor adapter and layer, let $R_{\mathrm{SOA}}$ and $R_{\mathrm{random}}$ denote the final transformations obtained under the two initializations. We evaluate
\begin{equation}
    R(\alpha)=(1-\alpha)R_{\mathrm{SOA}}+\alpha R_{\mathrm{random}},
    \qquad \alpha\in[0,1].
    \label{eq:r_interpolation}
\end{equation}
At 201 equally spaced values of $\alpha$, we record the alignment loss, regularized GRA optimization objective, and minimum singular value across the interpolated matrices. Both benchmarks show a pronounced sampled loss peak near $\alpha=0.5$, far above either endpoint loss, while the minimum singular value is near zero (\Cref{fig:r_loss_barrier}).

The midpoint peak has a direct geometric explanation. By \Cref{prop:singular_crossing} in \Cref{sec:proof}, the midpoint of two orthogonal matrices with opposite determinant signs is singular, and more generally any continuous path between invertible matrices with opposite determinant signs must cross a singular matrix. Our optimized endpoint matrices remain nearly orthogonal, and many corresponding pairs have opposite determinant signs. Near the resulting singular crossings, the inverse-factor term $R^{-1}A$ can be strongly amplified, explaining the observed loss peaks in \Cref{fig:r_loss_barrier}. In this nonconvex landscape, SOA supplies a better initial factor match whose loss advantage persists through local refinement.
\par

\FloatBarrier
\section{Extended Analyses}
\label{app:extended}
This appendix collects additional analyses and experiments that further support the main claims: anchor and training-seed sensitivity (\Cref{app:anchor}), a newer backbone (\Cref{app:qwen}), an alternative BBH source-adapter pool (\Cref{app:bbh_pool}), protocol-matched leave-target-out comparisons for LoRAHub (\Cref{app:lorahub}) and LoraRetriever (\Cref{app:retriever}), a negative-control Anchor-Repulsion study and a LoRI-D training-time comparison (\Cref{app:lori}), task-level Magnitude-Prune deltas (\Cref{app:mp}), and controlled equivalent reparameterizations (\Cref{app:reparameterization}).

\subsection{Anchor and Training-Seed Sensitivity}
\label{app:anchor}
\begin{figure}[H]
    \centering
    \includegraphics[width=0.77\linewidth]{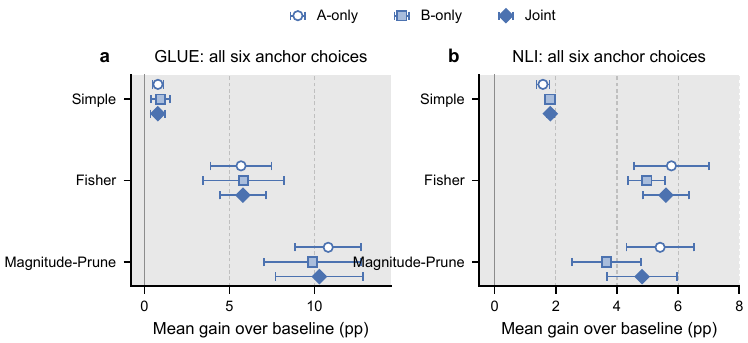}
    \caption{All-anchor sensitivity on GLUE and NLI. Points show the mean gain over the unaligned main-table baseline; error bars show $\pm 1$ sample standard deviation across six anchor choices. They do not represent training-seed uncertainty or confidence intervals. Marker shape distinguishes A-only, B-only, and Joint objectives.}
    \label{fig:anchor_sensitivity}
\end{figure}

The main tables report a single \emph{medoid} anchor, i.e., the adapter with the smallest mean Frobenius distance to the rest, which we adopt as a fixed, data-free gauge; for the NLI pool this is the MNLI adapter, whose row in \Cref{tab:anchor} supplies the NLI/Simple GRA entries of \Cref{tab:performance_comparison_nli}. For a fixed anchor, each entry first averages accuracy over the six benchmark tasks. \Cref{fig:anchor_sensitivity} then reports the mean and sample standard deviation of these six-task scores across all six anchor choices for three representative fusion methods. These standard deviations measure anchor sensitivity, not training-seed uncertainty or confidence intervals. All all-anchor means remain above their unaligned baselines, although the variation is non-negligible in several GLUE settings.

\begin{table}[t]
    \centering
    \scriptsize
    \tabcolsep=3.2pt
    \begin{tabular}{l|ccc|c}
        \toprule
        \textbf{Anchor task} & $\mathbf{GRA(A)}$ & $\mathbf{GRA(B)}$ & $\mathbf{GRA(J)}$ & \textbf{Avg.} \\
        \midrule
        MNLI    & 48.71 & 48.81 & 49.01 & 48.84 \\
        QNLI    & 48.76 & 48.72 & 48.94 & 48.81 \\
        RTE     & 48.96 & 49.11 & 49.04 & 49.04 \\
        SciTail & 48.34 & 48.82 & 48.73 & 48.63 \\
        SICK    & 48.59 & 48.86 & 48.83 & 48.76 \\
        SNLI    & 48.63 & 49.06 & 48.89 & 48.86 \\
        \midrule
        \textbf{Mean $\pm$ SD} & 48.67$\pm$0.21 & 48.90$\pm$0.15 & 48.91$\pm$0.12 & 48.82$\pm$0.13 \\
        \bottomrule
    \end{tabular}
    \caption{Individual NLI/Simple anchor runs. Each body row is the six-task accuracy mean for one anchor; the final row reports mean $\pm$ sample standard deviation across all six anchors. MNLI is the medoid anchor, so its row gives the NLI/Simple GRA entries of \Cref{tab:performance_comparison_nli}.}
    \label{tab:anchor}
\end{table}

\noindent\textbf{Training-Seed Variability.}
The anchor sweep above measures anchor sensitivity rather than uncertainty from independently trained adapter pools. To assess training variability separately, we independently retrain source adapters with two additional training seeds (42 and 43) for subsets of the original task pools: RTE, SICK, and SciTail for NLI, and RTE and MRPC for GLUE. For each seed, we fuse only the retrained subset adapters and evaluate the fused adapter on the same subset tasks. \Cref{tab:seed} reports the mean accuracy over these tasks for baseline fusion and fusion with GRA(J). Because these pools contain only the retrained subsets, their absolute scores are not comparable with the six-adapter results in \Cref{tab:performance_comparison_GLUE,tab:performance_comparison_nli}. On NLI, Fisher, Magnitude-Prune, and TIES improve under both training seeds, whereas Simple improves under seed 42 and decreases under seed 43. All reported GLUE methods improve under both seeds.

\begin{table}[H]
    \centering
    \small
    \setlength{\tabcolsep}{6pt}
    \renewcommand{\arraystretch}{1.1}
    \begin{tabular}{@{}ll|cc|cc@{}}
    \toprule
    & & \multicolumn{2}{c|}{Training seed 42} & \multicolumn{2}{c}{Training seed 43} \\
    Pool & Fusion & Baseline & +GRA(J) & Baseline & +GRA(J) \\
    \midrule
    NLI & Simple & 53.17 & 53.35 & 50.60 & 50.21 \\
    NLI & Fisher & 56.76 & 63.39 & 51.65 & 54.89 \\
    NLI & Magnitude-Prune & 55.98 & 58.72 & 51.50 & 54.32 \\
    NLI & TIES & 52.94 & 53.34 & 49.98 & 50.61 \\
    \midrule
    GLUE & Simple & 53.06 & 53.79 & 56.73 & 58.15 \\
    GLUE & Fisher & 54.09 & 54.34 & 57.17 & 58.44 \\
    GLUE & Magnitude-Prune & 53.66 & 53.97 & 57.82 & 58.80 \\
    GLUE & TIES & 52.63 & 53.84 & 57.70 & 58.95 \\
    \bottomrule
    \end{tabular}
    \caption{Training-seed check on retrained subset pools (NLI: RTE, SICK, SciTail; GLUE: RTE, MRPC). For each seed, only the retrained subset adapters are fused; scores are mean accuracy (\%) over the subset tasks and are not comparable with the six-adapter main tables.}
    \label{tab:seed}
\end{table}
\par

\FloatBarrier
\subsection{Results on Qwen}
\label{app:qwen}
\begin{figure}[H]
    \centering
    \includegraphics[width=0.77\linewidth]{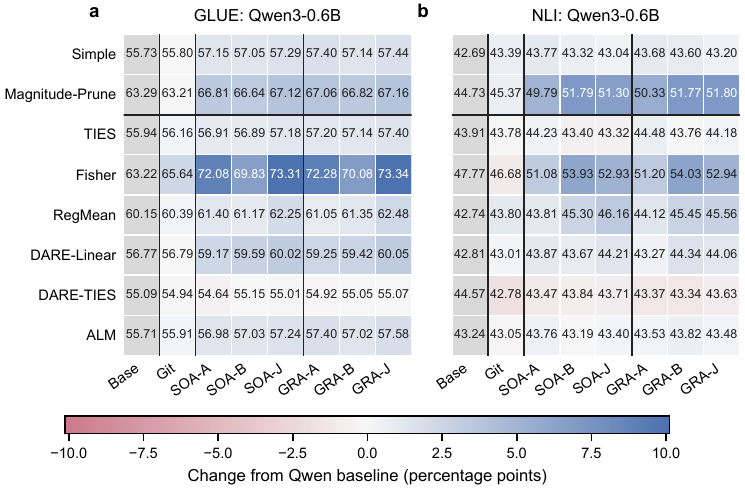}
    \caption{Full alignment grid on \texttt{Qwen3-0.6B}. Cell text gives absolute six-task accuracy; the gray Base column gives the unaligned score, and color gives each aligned cell's percentage-point change from it. Positive average gains transfer to the newer backbone, while the visible negative cells make the method-specific exceptions explicit.}
    \label{fig:qwen_heatmap}
\end{figure}

GLUE and NLI are used here as controlled LoRA-merging testbeds that provide task-specific adapters and standardized metrics; recent LoRA-merging and alignment work continues to use them as controlled fusion testbeds~\citep{zhao2025merging,zhang2025unraveling,stoica2025model}. To verify that our conclusions are not tied to the original \texttt{Llama-3.1-8B} setting, we additionally run the full SOA/GRA grid on \texttt{Qwen3-0.6B} (\Cref{fig:qwen_heatmap}). The Qwen3-0.6B runs show broad positive average gains with method-specific exceptions, indicating that the alignment effect also transfers to a newer backbone.

\FloatBarrier
\subsection{Alternative BBH Source-Adapter Pool}
\label{app:bbh_pool}
To examine how the modest BBH gains depend on source-adapter selection, we randomly sample 30 existing Flan-T5-Large adapters once from the LoRAHub candidate pool and use this same pool for all 27 BBH tasks. \Cref{tab:bbh_pool} reports the mean accuracy over the 27 tasks for baseline fusion and fusion with GRA. Because the source pool differs from the one used in \Cref{tab:performance_comparison_bbh}, the absolute scores are not directly comparable. Both fusion methods show small positive average gains with this alternative source selection.

\begin{table}[H]
    \centering
    \small
    \setlength{\tabcolsep}{10pt}
    \renewcommand{\arraystretch}{1.1}
    \begin{tabular}{@{}l|c|cc@{}}
    \toprule
    Fusion & Baseline & +GRA(A) & +GRA(J) \\
    \midrule
    Simple & 19.58 & 19.61 & 19.61 \\
    LoRAHub & 27.35 & 27.42 & 27.54 \\
    \bottomrule
    \end{tabular}
    \caption{BBH mean accuracy (\%) over all 27 tasks with an alternative pool of 30 Flan-T5-Large source adapters sampled once from the LoRAHub candidate pool.}
    \label{tab:bbh_pool}
\end{table}
\par

\FloatBarrier
\subsection{Protocol-Matched Leave-Target-Out LoRAHub}
\label{app:lorahub}
LoRAHub is gradient-free and estimates merge weights from a few target-task examples, so a 5-shot search is consistent with its protocol. However, LoRAHub is designed for cross-task composition on unseen target tasks, whereas our GLUE/NLI setup contains one trained adapter per evaluation subtask; directly including the target task's own adapter would make the comparison less faithful. We therefore add a protocol-matched leave-target-out setting: for each target subtask, we use 5 target-task examples only for LoRAHub weight search, exclude the target task's own adapter from the candidate pool, merge only the remaining adapters, and evaluate on the target task (\Cref{tab:retrieval_protocols}). Even for this weight-search-based method, post-hoc factor alignment remains applicable and improves the resulting cross-task composition.

\subsection{Leave-Target-Out LoraRetriever Fusion}
\label{app:retriever}
The relevant distinction for our method is whether a pipeline fuses adapters through the materialized update $\Delta W = BA$ or through the LoRA factors $A$ and $B$. Because GRA preserves $\Delta W$, it is neutral for pipelines that operate only on the materialized update, and only affects procedures that still compose the factors. This makes LoraRetriever a suitable check: following the same leave-target-out principle, for each target subtask we exclude the target task's own adapter from the retrieval pool, retrieve multiple non-target adapters, and compose the top-$k$ ($k=3$) retrieved adapters with factor-space fusion (\Cref{tab:retrieval_protocols}). Post-hoc factor alignment improves the resulting factor-space fusion over the corresponding LoraRetriever baseline. By contrast, methods such as Mixture of LoRA Experts and LoRA on the Go do not meet the factor-space fusion condition and are therefore outside the applicable scope rather than conflicting baselines.

\begin{table}[H]
    \centering
    \small
    \tabcolsep=3.5pt
    \begin{tabular}{l|l|c|ccc}
        \toprule
        \textbf{Pipeline} & \textbf{Benchmark} & \textbf{Baseline} & $\mathbf{GRA(A)}$ & $\mathbf{GRA(B)}$ & $\mathbf{GRA(J)}$ \\
        \midrule
        LoRAHub & GLUE & 51.01 & 54.75 & 54.41 & 54.62 \\
        LoRAHub & NLI  & 49.00 & 50.03 & 50.34 & 50.64 \\
        \midrule
        LoraRetriever & GLUE & 53.47 & 54.79 & 54.09 & 54.63 \\
        LoraRetriever & NLI  & 49.39 & 52.48 & 52.44 & 52.63 \\
        \bottomrule
    \end{tabular}
    \caption{Protocol-matched leave-target-out composition. LoRAHub uses five target-task examples for weight search; LoraRetriever composes the top three retrieved non-target adapters. In both cases, the target task's adapter is excluded from the candidate pool.}
    \label{tab:retrieval_protocols}
\end{table}

\FloatBarrier
\subsection{Negative Control (Anchor-Repulsion) and LoRI-D Comparison}
\label{app:lori}
\begin{figure}[H]
    \centering
    \includegraphics[width=0.77\linewidth]{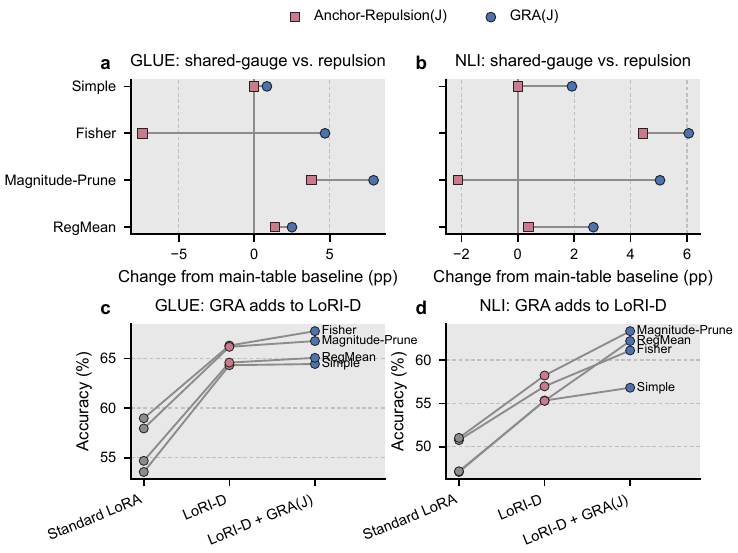}
    \caption{Negative-control and compatibility analyses. (a--b) Changes relative to the unaligned main-table baselines for GRA(J) and Anchor-Repulsion(J). Anchor-Repulsion differs in both objective direction and initialization. (c--d) Standard-LoRA unaligned fusion, separately trained LoRI-D adapters, and GRA(J) applied to the same LoRI-D checkpoints. Only the LoRI-D-to-LoRI-D+GRA transition isolates post-hoc alignment.}
    \label{fig:controls_compatibility}
\end{figure}

\noindent\textbf{Anchor-Repulsion negative control.}
To test whether the \emph{direction} of alignment matters, we run Anchor-Repulsion on the same standard-LoRA checkpoints, fusion rules, and evaluation splits used in the main tables. As shown in \Cref{fig:controls_compatibility}a--b, it pushes the joint factors away from the anchor and starts from a random rotator, whereas GRA(J) pulls toward the shared gauge from the SOA solution. The comparison therefore changes both objective direction and initialization and is treated as a negative control rather than a one-variable ablation. The unaligned and GRA(J) values are copied from the main tables. Anchor-Repulsion is below GRA(J) in all eight listed settings, although it can remain above the unaligned baseline in some cases.

\noindent\textbf{LoRI-D training-time comparison.}
LoRI is a training-time method that learns task adapters toward approximately orthogonal update subspaces, operating on the induced update $\Delta W_i = B_iA_i$; our method instead performs a post-hoc factor-space gauge alignment that preserves each $\Delta W_i$ exactly. The two are therefore complementary rather than conflicting. \Cref{fig:controls_compatibility}c--d separates two comparisons: the Standard-LoRA points reproduce the unaligned fusion baselines from the main tables and use a different adapter pool from LoRI-D, whereas the within-LoRI-D transition compares the same LoRI-D checkpoints before and after GRA(J). Every within-LoRI-D transition is positive, showing that post-hoc alignment can add to the training-time construction when the fusion rule remains coordinate-sensitive.

\FloatBarrier
\subsection{Per-Task Breakdown of Magnitude-Prune Gains}
\label{app:mp}
\begin{figure}[H]
    \centering
    \includegraphics[width=0.77\linewidth]{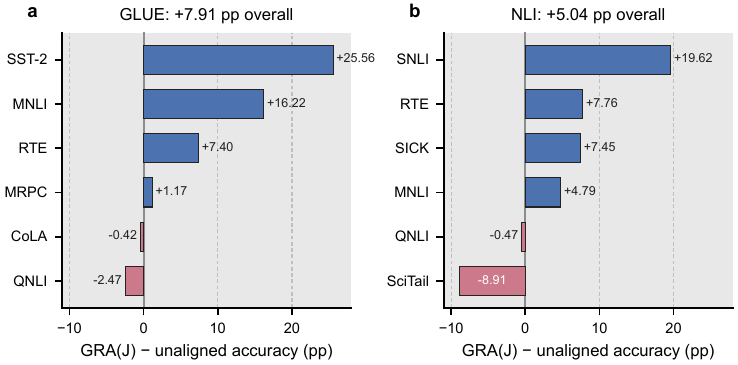}
    \caption{Per-task percentage-point deltas for Magnitude-Prune under GRA(J), computed as aligned minus unaligned accuracy. Blue and pink bars denote positive and negative changes.}
    \label{fig:mp_task_deltas}
\end{figure}

To expose where the Magnitude-Prune gains come from, \Cref{fig:mp_task_deltas} reports task-level changes under $\mathrm{GRA}(J)$. The aggregate gains are $65.86-57.95=+7.91$ points on GLUE and $56.06-51.02=+5.04$ points on NLI. The per-task distribution is highly heterogeneous, with large gains on some tasks and decreases on others, a pattern compatible with the threshold sensitivity of a hard pruning rule. Factor-wise magnitude pruning depends on the chosen coordinates: GRA preserves every source update $B_iA_i$ but can change which factor entries survive at the same sparsity, so alignment can affect the pruning decisions as well as subsequent factor composition. Its shared factor-matching objective does not directly optimize the pruned model's accuracy on each task, and these task-level results characterize the resulting tradeoffs.

\FloatBarrier
\subsection{Equivalent Reparameterization Analysis}
\label{app:reparameterization}
This subsection details the controlled reparameterization test summarized in \Cref{tab:rte_copies}. To isolate the effect of factor coordinates, we reparameterize each adapter as $B_i'=B_iQ_i$ and $A_i'=Q_i^{-1}A_i$ and numerically verify that $B_i'A_i'=B_iA_i$. In the identical-adapter test, we form six copies of the same RTE adapter, keep one copy as a fixed reference, and independently apply orthogonal transformations to the other five copies. Since all copies represent the same source update, the accuracy drop under Simple fusion and its recovery under GRA(J) in \Cref{tab:rte_copies} are caused by factor coordinates alone.

We then test the original six-adapter NLI and GLUE pools. Every adapter and layer is independently transformed using either an orthogonal matrix or a general invertible matrix with condition number 2 and transformation seed 101. The selected medoid anchor remains unchanged in all four settings. Alongside six-task mean accuracy, we measure the fused-update deviation for each fusion method $m$:
\begin{equation}
    d_{\mathrm{upd}}^{(m)}
    =\max_{\ell}
    \frac{\|\Delta W'_{m,\ell}-\Delta W_{m,\ell}\|_F}
         {\|\Delta W_{m,\ell}\|_F},
    \label{eq:update_deviation}
\end{equation}
where $\Delta W_{m,\ell}$ and $\Delta W'_{m,\ell}$ are the fused updates at layer $\ell$ before and after reparameterization, respectively, using the same fusion method $m$.

\begin{table}[t]
    \centering
    \footnotesize
    \setlength{\tabcolsep}{4pt}
    \renewcommand{\arraystretch}{1.15}
    \begin{tabular}{@{}llrrrrrr@{}}
    \toprule
    & & \multicolumn{3}{c}{Accuracy (\%)} & \multicolumn{3}{c}{$d_{\mathrm{upd}}^{(m)}$} \\
    \cmidrule(lr){3-5}\cmidrule(l){6-8}
    Pool & Transform & Simple & SOA(J) & GRA(J) & Simple & SOA(J) & GRA(J) \\
    \midrule
    NLI & Orthogonal & 47.22 & 50.27 & 50.47 & 1.31 & $3.18\times10^{-6}$ & 0.000394 \\
    NLI & General, $\kappa(Q)=2$ & 47.16 & 50.43 & 50.35 & 1.39 & 0.540 & 0.540 \\
    \midrule
    GLUE & Orthogonal & 52.76 & 52.93 & 53.16 & 1.21 & $4.97\times10^{-6}$ & 0.000736 \\
    GLUE & General, $\kappa(Q)=2$ & 53.17 & 53.47 & 53.35 & 1.30 & 0.479 & 0.479 \\
    \bottomrule
    \end{tabular}
    \caption{Equivalent reparameterizations of the original six-adapter pools. Accuracy is the six-task mean; update deviation compares each method's fused update with its own result on the original factors, as defined in \Cref{eq:update_deviation}.}
    \label{tab:reparam_pools}
\end{table}

In all four settings, SOA(J) and GRA(J) produce fused updates closer to their original-factor results and achieve higher accuracy than Simple averaging. The update deviations are much smaller under orthogonal transformations than under general invertible transformations. Under general invertible transformations, the deviations do not establish complete invariance, although our methods still achieve lower $d_{\mathrm{upd}}^{(m)}$ than Simple. These results support mitigation of coordinate sensitivity in the tested settings.
\par

\FloatBarrier
\section{Theoretical Proof}
\label{sec:proof}

\noindent\textbf{\Cref{prop:lora_sym}.}
Let $\theta = \{A, B\}$ be the weight update of a LoRA adapter, where $B \in \mathbb{R}^{d \times r}$ and $A \in \mathbb{R}^{r \times k}$. 
For any invertible matrix $R \in \mathbb{R}^{r \times r}$ (i.e., $rank(R)=r$), the reparameterization
\begin{equation}
    \tilde{B} = BR, \qquad \tilde{A} = R^{-1}A
\end{equation}
preserves the LoRA update, namely $\tilde{B}\tilde{A} = BA$ (equivalently, $\Delta \tilde{W}=\Delta W$).

\begin{proof}\label{pro:posi}
Let $R\in\mathbb{R}^{r\times r}$ be invertible and define $\tilde{B}=BR$ and $\tilde{A}=R^{-1}A$. Then
\[
\tilde{B}\tilde{A}=(BR)(R^{-1}A)=B(RR^{-1})A=BA.
\]
Hence, the induced LoRA update is unchanged: $\Delta\tilde{W}=\tilde{B}\tilde{A}=BA=\Delta W$.
\end{proof}

\noindent\textbf{\Cref{thm:soa_opt_abonly}.}
For either objective in \Cref{eq:soa_ABonly_min}, we define the correlation matrix as:
\begin{equation}
M=
\begin{cases}
B_i^{\top}B_0, & \text{(B-only)},\\
A_iA_0^{\top}, & \text{(A-only)},
\end{cases}
\end{equation}
where $\{A_0,B_0\}$ is the anchor adapter.
Let $M=U\Sigma V^{\top}$ be its singular value decomposition. Then the optimal orthogonal alignment is
\begin{equation}
R^* = UV^{\top}\in \mathcal{O}(r).
\end{equation}
\begin{proof}\label{pro:abonly}
We prove the B-only case; the A-only case follows identically.
We consider:
\begin{align*}
&\min_{R\in\mathcal{O}(r)} \|B_iR - B_0\|_F^2 \\
=&\min_{R\in\mathcal{O}(r)} \langle B_iR-B_0,\; B_iR-B_0\rangle_F \\
=&\|B_i\|_F^2+\|B_0\|_F^2 - 2\max_{R\in\mathcal{O}(r)} \langle B_iR,\; B_0\rangle_F.
\end{align*}
Hence, the above minimization is equivalent to
\begin{align*}
&\max_{R\in\mathcal{O}(r)} \langle B_iR,\; B_0\rangle_F \\
=&\max_{R\in\mathcal{O}(r)} \mathrm{tr}\!\left((B_iR)^\top B_0\right) \\
=&\max_{R\in\mathcal{O}(r)} \mathrm{tr}\!\left(R^\top B_i^\top B_0\right) \\
=&\max_{R\in\mathcal{O}(r)} \langle R,\; B_i^\top B_0\rangle_F \\
=&\max_{R\in\mathcal{O}(r)} \langle R,\; M\rangle_F,
\end{align*}
which is an Orthogonal Procrustes problem~\citep{schonemann1966generalized,gower2004procrustes}. Let $M=U\Sigma V^\top$ be the SVD, we have:
\begin{align*}
\max_{R\in\mathcal{O}(r)} \langle R,\; M\rangle_F
&=\max_{R\in\mathcal{O}(r)} \langle R,\; U\Sigma V^\top\rangle_F \\
&=\max_{R\in\mathcal{O}(r)} \mathrm{tr}\!\left(\Sigma\, U^\top R V\right).
\end{align*}
Since $U^\top R V\in \mathcal{O}(r)$ and $\Sigma$ is diagonal with nonnegative entries,
$\mathrm{tr}(\Sigma\,Q)\le \mathrm{tr}(\Sigma)$ for any $Q\in\mathcal{O}(r)$, and the equality is achieved when $Q=I$.
Therefore the maximizer satisfies $U^\top R V=I$, i.e., $R^* = UV^\top$.
\end{proof}
\noindent\textbf{\Cref{thm:soa_opt_joint}.}
We define:
\begin{equation}
M_{\mathrm{joint}} = B_i^{\top}B_0 + A_iA_0^{\top}.
\end{equation}
Let $M_{\mathrm{joint}} = U\Sigma V^{\top}$ be its singular value decomposition. Then the optimal orthogonal transformation for the objective in \Cref{eq:soa_joint_min} is
\begin{equation}
R_i^* = UV^{\top}\in \mathcal{O}(r).
\end{equation}
\begin{proof}\label{pro_joint}
By Theorem~\ref{thm:soa_opt_abonly}, each squared alignment term admits an equivalent Orthogonal Procrustes form:
\begin{align*}
\min_{R\in\mathcal{O}(r)}\|B_iR-B_0\|_F^2 
&\Longleftrightarrow 
\max_{R\in\mathcal{O}(r)} \langle R,\; B_i^\top B_0\rangle_F,\\
\min_{R\in\mathcal{O}(r)}\|R^{\top}A_i-A_0\|_F^2 
&\Longleftrightarrow 
\max_{R\in\mathcal{O}(r)} \langle R,\; A_iA_0^\top\rangle_F.
\end{align*}
Therefore, \Cref{eq:soa_joint_min} is equivalent to a single Procrustes objective
\begin{equation}\label{eq:orthogonal_procrustes_joint_compact}
\max_{R\in\mathcal{O}(r)} \left\langle R,\; B_i^\top B_0 + A_iA_0^\top \right\rangle_F
=
\max_{R\in\mathcal{O}(r)} \langle R,\; M_{\mathrm{joint}}\rangle_F.
\end{equation}
Let $M_{\mathrm{joint}}=U\Sigma V^\top$ be the SVD. Then
\begin{align*}
\max_{R\in\mathcal{O}(r)} \langle R,\; M_{\mathrm{joint}}\rangle_F
&=\max_{R\in\mathcal{O}(r)} \langle R,\; U\Sigma V^\top\rangle_F \\
&=\max_{R\in\mathcal{O}(r)} \mathrm{tr}\!\left(\Sigma\,U^\top RV\right) \\
&=\mathrm{tr}(\Sigma),
\end{align*}
where the maximum is attained when $U^\top RV=I$, i.e., $R_i^*=UV^\top$.
Similar results are provided in~\citep{zhang2025beyond} as well.
\end{proof}

\begin{proposition}[Singular Crossing]
\label[proposition]{prop:singular_crossing}
Let $Q_0,Q_1\in\mathcal{O}(r)$ satisfy $\det(Q_0)\det(Q_1)=-1$. Then the midpoint $\frac{1}{2}(Q_0+Q_1)$ is singular. More generally, any continuous path $\gamma:[0,1]\to\mathbb{R}^{r\times r}$ whose endpoints $\gamma(0)$ and $\gamma(1)$ are invertible with $\det\gamma(0)\det\gamma(1)<0$ passes through a singular matrix.
\end{proposition}
\begin{proof}
The relative transformation $P=Q_0^\top Q_1$ is orthogonal with $\det(P)=\det(Q_0)\det(Q_1)=-1$. Its eigenvalues have unit modulus, non-real eigenvalues occur in conjugate pairs whose product is one, and the product of all eigenvalues equals $\det(P)=-1$; hence $-1$ is an eigenvalue, and there exists $v\ne0$ with $Pv=-v$. Consequently, $Q_1v=Q_0Pv=-Q_0v$ and
\begin{equation}
    \big[(1-\alpha)Q_0+\alpha Q_1\big]v=(1-2\alpha)Q_0v,
    \qquad \alpha\in[0,1].
    \label{eq:midpoint_singularity}
\end{equation}
At $\alpha=1/2$, the nonzero vector $v$ lies in the kernel, so the midpoint is singular. For the general statement, $t\mapsto\det\gamma(t)$ is continuous and takes values of opposite signs at $t=0$ and $t=1$, so by the intermediate value theorem $\det\gamma(t^\star)=0$ for some $t^\star\in(0,1)$.
\end{proof}

\end{document}